\documentclass[10pt]{article}

\usepackage[textwidth=16.8cm, textheight=21.0cm, footnotesep=1.5em]{geometry}
\usepackage[utf8]{inputenc} 
\usepackage{amsmath,amsfonts}
\usepackage{mismath}
\usepackage{algorithm}
\usepackage{algpseudocodex}
\usepackage[numbers,sort]{natbib}

\usepackage{array}
\usepackage{textcomp}
\usepackage{stfloats}
\usepackage{url}
\usepackage{verbatim}
\usepackage{graphicx}
\usepackage{mathtools}
\usepackage{siunitx}
\usepackage{hyperref}
\usepackage{cleveref}
\usepackage{enumitem}
\usepackage[table]{xcolor}
\usepackage{stmaryrd}
\usepackage{textcomp}
\usepackage{multirow}
\usepackage{booktabs}
\usepackage{xr}
\usepackage[parfill]{parskip}  
\usepackage{arydshln}
\usepackage{multirow}
\usepackage{xr}
\usepackage{placeins}
\usepackage[hang]{footmisc}

\newcommand{\bZ}{\boldsymbol{Z}}

\newcommand{\bAl}{\boldsymbol{A}}

\newcommand{\bY}{\boldsymbol{Y}}

\newcommand{\bW}{\boldsymbol{W}}

\newcommand{\bL}{\boldsymbol{L}}

\newcommand{\bP}{\boldsymbol{P}}

\newcommand{\pic}{\pi_{c}}
\newcommand{\bx}{\boldsymbol{x}}
\newcommand{\bxn}{\boldsymbol{x}_{n}}

\newcommand{\bTheta}{\boldsymbol{\Theta}}

\newcommand{\bmuc}{\boldsymbol{\mu}_{c}}

\newcommand{\bAc}{\boldsymbol{\Lambda}_{c}}
\newcommand{\bS}{\boldsymbol{S}}
\newcommand{\bD}{\boldsymbol{D}}
\newcommand{\bIdentity}{\boldsymbol{I}}
\newcommand{\bz}{\boldsymbol{z}}

\newcommand{\qnc}{q_{n}(c\,|\,\bTheta)}
\newcommand{\bKK}{\boldsymbol{\KK}}

\newcommand{\RR}{\mathbb{R}}

\newcommand{\KK}{{\mathcal K}}

\newcommand{\FF}{{\mathcal F}}
\newcommand{\HH}{{\mathcal H}}

\newcommand{\ct}{\tilde{c}}

\newcommand{\KKn}{\KK_{n}}

\DeclareMathOperator*{\argmax}{argmax}
\newcommand{\myargmax}[1]{ \underset{#1}{\argmax} }

\newcommand{\myparagraph}[1]{\vspace{0.5em}\textit{#1:}\hspace{0.5em}}

\newcommand{\diva}{DiVA-1}
\newcommand{\divaens}{DiVA}

\newcommand{\myhdashline}{%
    \hdashline
    \noalign{\vspace{0.5em}}%
}

\definecolor{brightred}{rgb}{1.0,0.1,0.1}

\newcolumntype{R}[1]{>{\raggedleft\arraybackslash}p{#1}}
\newcolumntype{L}[1]{>{\raggedright\arraybackslash}p{#1}}

\DeclareMathAlphabet{\mathsfit}{T1}{\sfdefault}{\mddefault}{\sldefault}

\Crefname{appendix}{Appendix}{Appendices}
\crefname{appendix}{Appendix}{Appendices}
\Crefname{figure}{Fig.}{Figs.}
\crefname{figure}{Fig.}{Figs.}
\Crefname{section}{Sec.}{Secs.}
\crefname{section}{Sec.}{Secs.}
\Crefname{equation}{Eq.}{Eqs.}
\crefname{equation}{Eq.}{Eqs.}
\Crefname{table}{Tab.}{Tabs.}
\crefname{table}{Tab.}{Tabs.}
\Crefname{algorithm}{Alg.}{Algs.}
\crefname{algorithm}{Alg.}{Algs.}

\begin{document}

\title{
    A Single Label is All You Need: Density-based Label Propagation on Vision Transformer Embeddings \\[0.5em]
}

\author{Sebastian Salwig*, Till Kahlke and J\"org L\"ucke}
\date{\raggedright {\small Artificial Intelligence Lab, Department of Computer Science\\
        Faculty of Mathematics, Computer Science and Physics\\
        Innsbruck Research Center for Artificial Intelligence\\
        University of Innsbruck\\
        6020 Innsbruck, Austria\\}
}

\maketitle

\renewcommand*{\thefootnote}{\fnsymbol{footnote}}
\footnotetext[1]{Corresponding author \\[0.5em]  email addresses: \texttt{\{sebastian.salwig, till.kahlke, joerg.luecke\}@uibk.ac.at} \\[0.5em] The source code is available at \url{https://github.com/salwig/diva}.}
\renewcommand*{\thefootnote}{\arabic{footnote}}

\begin{abstract}%
    \noindent We address the task of image classification with extremely few labels by combining state-of-the-art graph-based semi-supervised learning (GSSL) with state-of-the-art self-supervised image embeddings.
    Concretely, we employ an ensemble approach based on a GSSL method that constructs sparse graphs for label propagation on flexible mixtures of factor analyzers.
    To obtain high-quality embeddings, we leverage recent self-supervised vision transformers, particularly \mbox{DINOv3}.
    Our approach combines large-scale representations learned by two different model architectures, comprising up to 840\,M parameters for \mbox{DINOv3} and up to 717\,M parameters for an ensemble of GSSL models.
    Nevertheless, learning remains highly efficient, as \mbox{DINOv3} is applied with frozen parameters and the GSSL ensemble is trained via sublinear variational optimization.
    For instance, training on ImageNet-1k requires fewer than ten GPU hours.
    We evaluate our approach on four standard computer vision benchmarks (CIFAR-10, CIFAR-100, STL-10, and ImageNet-1k) at the natural limit of one label per class as well as in settings with few labels per class.
    Across all four benchmarks, we report new state-of-the-art results.
    On ImageNet-1k with just five labels per class, our method obtains Top-1 and Top-5 error rates below \SI{20}{\%} and \SI{6}{\%}, respectively.
    On CIFAR-10 with only one label per class, our approach is the first to achieve a median error rate below \SI{1}{\%}.
    \vfill{}
\end{abstract}

\section{Introduction}
\label{sec:intro}

Visual object classification is a fundamental task in computer vision, and serves as the foundation for a wide range of applications that rely on the automated analysis of visual data.
Advances in image acquisition technologies have made it increasingly easy to collect high-quality images, leading to a continuous growth in dataset sizes.
In contrast, the cost to provide high quality labels remained comparably high, and manual annotation costs are typically proportional to the total number
of labels used.
To reduce the amount of manual supervision required for classifier training, two prominent research directions are {\em self-supervised} learning (self-SL) and {\em semi-supervised} learning (semi-SL).
While self-SL is able to provide high quality embeddings of complex data without relying on manual annotations, semi-SL improves classification by leveraging labeled as well as unlabeled data.

An important factor contributing to the success of both research directions has been the continued scaling to large model architectures enabled by substantial progress in training methods. While such sophisticated methods have improved predictive performance, state-of-the-art methods also come with substantial and increasing computational costs. For instance, training state-of-the-art semi-SL methods based on end-to-end optimization can require hundreds of GPU hours on state-of-the-art GPUs \cite{AssranEtAl2021,ZhaoEtAl2025,ZhengEtAl2023}.
Computational costs of self-SL methods, e.g., for vision transformers (ViTs) \cite{CaronEtAl2021a,OquabEtAl2024,SimeoniEtAl2026}, are still more substantial\footnote{DINOv3 with a ViT-7B backbone requires \num{61440} GPU hours \cite{SimeoniEtAl2026}.}.
However, once trained, ViTs can be applied without further modifications to different datasets and settings to obtain high-quality embeddings for subsequent semi-SL.
Consequently, using self-SL embeddings obtained through such `frozen' mappings as input to subsequent semi-SL methods can substantially reduce computational costs compared to end-to-end semi-SL.
But the performance of such combined approaches crucially depends on the quality of the underlying embeddings, the amount of available labeled data, and, importantly, the effectiveness of the subsequent semi-SL method.
Particularly when only very few labeled samples are available, semi-SL models must increasingly rely on unlabeled data to leverage the underlying data structure for classification.

To achieve high computational efficiency while maintaining strong performance in low-label regimes, we here investigate a combination of self-supervised visual representations \cite{CaronEtAl2021a,OquabEtAl2024,SimeoniEtAl2026} and graph-based semi-supervised learning (GSSL; e.g., \cite{ZhouEtAl2003,ZhuEtAl2003,WangEtAl2016,Zhang2023,SalwigEtAl2026b}).
Specifically, we use ViT-based representations in the form of DINOv3 \cite{SimeoniEtAl2026} to obtain high-quality embeddings.
The label information within the resulting embedding space is then effectively modeled using an ensemble approach based on the GSSL method v-MFA-GL \cite{SalwigEtAl2026b}.
GSSL methods \cite{WangEtAl2016,Zhang2023,SalwigEtAl2026b} are particularly well suited to settings with limited labeled data, as they leverage the structural relationships between labeled and unlabeled data.
However, conventional GSSL methods \cite{ZhouEtAl2003,ZhuEtAl2003} typically scale cubically with the number of data points, making their application to large datasets challenging or infeasible.
Density-based (also referred to as distribution-based) approaches such as v-MFA-GL \cite{SalwigEtAl2026b} or DDGL \cite{Zhang2023} address these scalability limitations by combining density modeling with graph-based label propagation.
The here used v-MFA-GL approach applies flexible density models in the form of mixtures of factor analyzers (MFAs; \cite{Ghahramani1996,Richardson2018}), which can be scaled to very large model sizes due to sublinear variational optimization techniques \cite{SalwigEtAl2025,HirschbergerEtAl2022}.

The high computational efficiency of v-MFA-GL makes it feasible to employ ensembles of large-scale GSSL models that operate on high quality embeddings provided by DINOv3.
By integrating ensemble learning as a central component, the resulting approach aims to achieve robust predictions in extremely low-label regimes, where predictions without using ensembles are particularly susceptible to uncertainty due to the severely limited amounts of supervision.
The resulting approach integrates three main components: \underline{DI}NO-based embeddings, \underline{v}ariationally accelerated learning, and ensemble-based label \underline{a}ssignments. We refer to this approach as \divaens{}.

\begin{figure*}[t]
    \centering
    \includegraphics[width=0.95\linewidth]{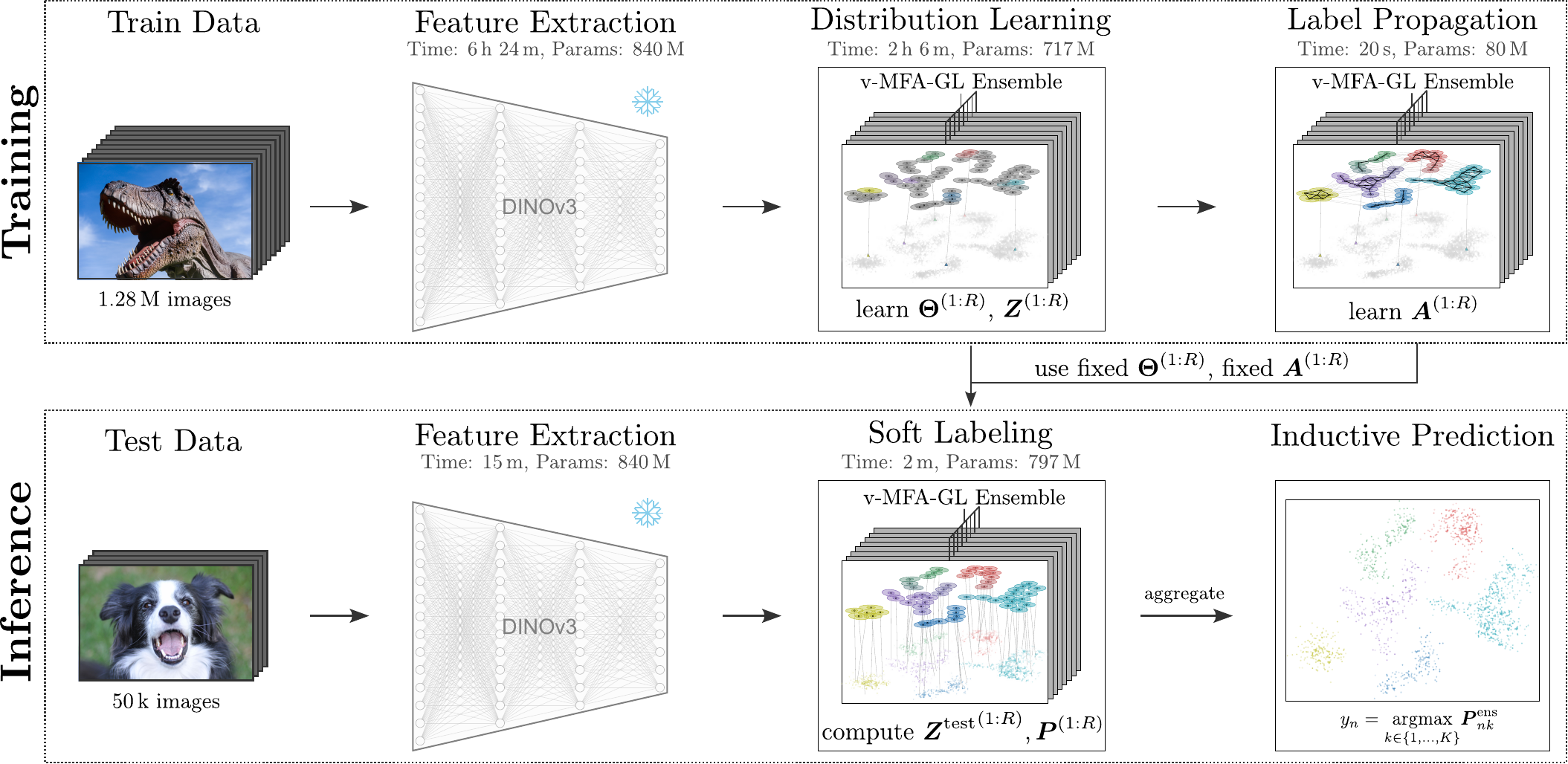}
    \caption{Illustration of \divaens{}. \textbf{Training:} We use the self-supervised DINOv3 model to embed the training data using its available `frozen' parameters.
        On the entire embedded training set, an ensemble of v-MFA-GL is sublinearly optimized.
        Each ensemble member provides a data-to-component matrix $\bZ^{(r)}$; and based on $\bZ^{(r)}$, a graph is constructed and used to derive a component-to-class matrix $\bAl^{(r)}$.
        \textbf{Inference:} Test data are first passed through DINOv3, and the learned density model parameters $\bTheta^{(r)}$ are used to obtain the data-to-component assignments ${\bZ^{\mathrm{test}}}^{(r)}$. The learned component-to-class assignments $\bAl^{(r)}$ are then used to obtain soft label assignments $\bP^{(r)}$, which are finally aggregated ($\bP^{\mathrm{ens}} = \tfrac{1}{R} \sum_r \bP^{(r)}$) to predict the labels of the test data (see \cref{fig:Z-A-and-P} for further illustrations). Stated runtimes and numbers of parameters refer to the setting of \divaens{} with DINOv3 ViT-H+ applied to ImageNet-1k (see \cref{sec:results} for details).}\label{fig:onecol}
\end{figure*}

\Cref{fig:onecol} illustrates the proposed \divaens{} approach and summarizes its computational efficiency and scalability.
In particular, this example configuration balances large-scale ViT embeddings with $840$\,M parameters with a density-based GSSL ensemble with $717$\,M parameters.
As the DINOv3 embedding is frozen, and the GSSL ensemble can be optimized sublinearly, the resulting combined approach features a very low training cost.

Our main contributions are summarized as follows:

\begin{itemize}
    \item \textbf{\divaens{}}: We define a novel approach (\divaens{}) that combines recent ViT foundation models \cite{CaronEtAl2021a,OquabEtAl2024,SimeoniEtAl2026} with an ensemble of density and graph-based semi-supervised learning (GSSL) \cite{SalwigEtAl2026b}.
    \item \textbf{State-of-the-Art Training Times}: Our approach enables highly efficient learning through feed-forward-only DINO passes and sublinear variational optimization of GSSL ensembles.
    \item \textbf{State-of-the-Art Performance on Few Labels}: We define and investigate a test-time inference framework based on the efficiently trained \divaens{} approach; and demonstrate state-of-the-art performance for few labels on CIFAR-10, CIFAR-100, STL-10, and ImageNet-1k.
\end{itemize}

\section{Related Work}
\label{sec:related_work}

{\bf Foundation Models for Vision.}
Foundation models have emerged as powerful tools trained on large-scale datasets, which can then be adapted to a wide range of downstream tasks.
Most related to this work are vision-only foundation models, which learn high-quality representations directly from images without relying on textual information, labels, or other modalities.
Prominent examples include MAE \cite{HeEtAl2022}, which learns visual representations by reconstructing randomly masked image patches; SwAV \cite{CaronEtAl2021b}, which uses clustering-based assignments across augmented views of the same image without requiring explicit negative examples; and EsViT \cite{LiEtAl2021b} which combines self-distillation with hierarchical representation learning across different image views and regions.
DINO \cite{CaronEtAl2021a} learns visual representations through self-distillation by matching student and teacher predictions across augmented views.
Building on this approach, DINOv2 \cite{OquabEtAl2024} and DINOv3 \cite{SimeoniEtAl2026} scale self-supervised pretraining to large and diverse datasets, yielding robust representations for downstream tasks such as classification, segmentation, object detection, and more.

    {\bf Semi-Supervised Learning.} The here most related semi-SL methods are graph-based semi-supervised learning (GSSL) methods (e.g., \cite{SongEtAl2022,ZhouEtAl2003,ZhuEtAl2003}), which capture the underlying structure of the data by constructing graphs that are then used for propagating label information along its edges.
To overcome the scalability limitations of conventional GSSL methods, density-based approaches model the underlying data density in the input space and exploit the resulting probabilistic representations for label propagation (e.g., \cite{WangEtAl2016,Zhang2023,SalwigEtAl2026b}).
Other graph-based methods applicable to semi-SL include graph neural networks, which can be applied to non-graph-structured data by constructing a graph using methods such as k-nearest neighbors (e.g., \cite{KipfWelling2017,VelickovicEtAl2018,YangEtAl2021}).
Further related research directions address learning with extremely limited labeled data \cite{KimEtAl2022, GuiEtAl2022, LucasEtAl2022, YangEtAl2026} or leverages self-supervised representation learning for subsequent semi-SL.
This includes approaches that leverage self-supervised representations together with supervised fine-tuning on a limited amount of labeled data \cite{AssranEtAl2022,ChenEtAl2020,HeEtAl2022,ZhouEtAl2021},
as well as methods that integrate self-supervised representation learning with semi-supervised objectives \cite{CaiEtAl2022,FiniEtAl2023}.
More recent methods employ self-supervised feature extraction followed by semi-SL classification using Gaussian mixture models \cite{YannEtAl2025} or constructing complementary views from pretrained models for co-training  \cite{RothenbergerEtAl2023}.
Related approaches also exploit relationships in the representation space, such as similarities between image embeddings, prototypes, and different views, to improve semi-SL \cite{LiEtAl2021,FanEtAl2023,ZhengEtAl2022,ZhengEtAl2023,AssranEtAl2021,NguyenEtAl2024b}.
Other successful approaches in computer vision build on consistency regularization under perturbations \cite{LaineEtAl2017,TarvainenEtAl2017,MiyatoEtAl2019}
and pseudo-labeling (e.g., \cite[][]{BerthelotEtAl2019,BerthelotEtAl2020,XieEtAl2020,SohnEtAl2020}),
which are also employed in many of the aforementioned methods.
A subsequent research direction aims to improve these approaches through adaptive or class-dependent confidence thresholds \cite{ZhangEtAl2021,WangEtAl2023a,ZhaoEtAl2025}, 
distribution alignment \cite{BerthelotEtAl2020,BerthelotEtAl2022},
and various other strategies \cite{XuEtAl2021,ChenEtAl2023,NguyenEtAl2024a}.
Teacher-student formulations provide a complementary mechanism for stabilizing training targets by generating supervision from a teacher or auxiliary model \cite{TarvainenEtAl2017,PhamEtAl2021,CaiEtAl2021,WengEtAl2022}.
With the widespread adoption of ViTs and larger pretrained models, modern semi-SL increasingly combines multiple training mechanisms, including, e.g., representation learning, teacher-student training, and pseudo-labeling within single frameworks \cite{CaiEtAl2022,HeEtAl2025,ZhaoEtAl2025,WengEtAl2022}.
Other approaches adapt pretrained vision-language representations to semi-SL using external data \cite{LiuEtAl2023},
while generative approaches synthesize additional training samples \cite{YouEtAl2023}
or jointly model labeled and unlabeled data \cite{ForsterEtAl2018}.

\section{Methodology}
\label{sec:methodology}

We consider a standard semi-SL setting for multi-class classification, where only a small fraction of the data is labeled.
Let the data points be images $\mathcal{X} = \bx^{\mathrm{img}}_{1:N}$, where each image $\bxn^{\mathrm{img}} \in \mathbb{R}^{\mathcal{W} \times \mathcal{H} \times \mathcal{C}}$, and $\mathcal{W}$, $\mathcal{H}$ and $\mathcal{C}$ denote the image width, height and number of color channels, respectively.
The labels are $\mathcal{Y} = y_{1:N_l}$, with the first $N_l$ data points labeled and with $y_n \in \{1,\ldots,K\}$. The remaining data points are unlabeled.

\subsection{Image Embedding}

Given a dataset of images, our aim is to first extract a high-quality feature representations using a vision foundation model.
Specifically, we employ the Vision Transformer (ViT)-based foundation model DINOv3 \cite{SimeoniEtAl2026} to obtain feature embeddings from the input images.
We remark that the proposed approach is not limited to the specifics of the DINO approach, but can also be used with other vision foundation model as long as embedding learning does not require labels and the embedding process after learning is sufficiently efficient.
Given a set of images $\bx^{\mathrm{img}}_{1:N}$, we extract the corresponding feature embeddings as
\begin{align}
    \bxn^{\mathrm{emb}} = f_{\phi}(\bxn^{\mathrm{img}}),
    \label{eq:feature_extraction}
\end{align}
where  $f_{\phi}$ denotes the feature extractor parameterized by $\phi$, and $\bxn^{\mathrm{emb}}$ represents the feature embedding of $\bxn^{\mathrm{img}}$.
For notational convenience, we subsequently  refer to the set of feature embeddings as $\bx_{1:N} := \bx^{\mathrm{emb}}_{1:N}$.

In the main experiments in \cref{sec:results}, we use DINOv3 models with ViT-L and ViT-H+ backbones, pretrained on a large-scale web dataset (see \cite{SimeoniEtAl2026}).
These models comprise approximately 300\,M and 840\,M parameters, respectively.
In \cref{appendix:alternative_backbones}, we further investigate the performance of our algorithm with smaller backbones, CNN-based architectures, and DINOv2 models \cite{OquabEtAl2024}.

\subsection{Density and Assignment Learning}
\label{sec:learning}

Given an embedding of the data, we use an ensemble-based approach for semi-SL, which is based on the v-MFA-GL method \cite{SalwigEtAl2026b}.
Each member of the ensemble first independently models the density of images
in the embedding space using mixtures of factor analyzers (MFAs).
Based on the learned density model, a graph is constructed and is subsequently used to encode the label information in the MFA mixture components through a component-to-label assignment matrix $\bAl$.

The MFA model provides soft assignments, denoted as $\bZ$, of data points to mixture components, while the matrix $\bAl$ encodes the soft assignments of mixture components to label classes.
By combining these two assignments, we obtain soft class predictions for the unlabeled data points.
The ensemble then aggregates the predictions of its individual members to produce the final label assignments.

\subsubsection{Learning of MFA-based Data Densities}
\label{sec:mfa-data-densities}

Gaussian mixture models (GMMs) are well-known universal density estimators, i.e., they approximate data densities (in $\RR^{D}$) arbitrarily well given a sufficiently large number of components (e.g.,\,\cite{ZeeviMeir1997,LiBarron1999}).
In this context, MFAs can be regarded as efficient approximations of GMMs, particularly for high-dimensional data (e.g., \cite{Ghahramani1996,Richardson2018,SalwigEtAl2025}).
The resulting density model is then given by
\begin{align}
    \label{eq:density_model}
    p(\bx\,|\, \bTheta) = \sum_{c} \pi_c \, \mathcal{N}(\bx;\, \bmuc,\, \bAc\bAc^\top + \bS),
\end{align}
where $\pi_c$ are the priors, $\bmuc$ are the means, $\bAc$ are the factor loading matrices and $\bS$ denotes a diagonal, shared covariance matrix.
By construction, MFAs naturally align well with the common submanifold assumption in semi-SL: The mixture components can model arbitrary correlations within local low-dimensional subspaces, which
gives rise to flexible density approximation in potentially intricate data submanifolds in the embedding space.

For high quality approximations of data densities, large MFA models are required, i.e., MFAs with a large number of mixture components have to be optimized.
Conventional training methods limit the scale of MFA models.
However, the v-MFA-GL algorithm addresses this limitation by employing a novel variational optimization technique whose runtime complexity scales sublinearly with the product of data and model sizes (see \cite{SalwigEtAl2025,SalwigEtAl2026b}).

Once the data density model has been successfully optimized, probabilistic assignments of data points to mixture components are computed and encoded in a data-to-component assignment matrix $\bZ$ as follows:
\begin{align}
    \label{eq:annealed_joints}
    Z_{nc} & =  \frac{p(c,\bxn\,|\,\bTheta)^{\beta}}{\sum_{c'\in \KKn}p(c',\bxn\,|\,\bTheta)^{\beta}} \delta(c\in \KKn). 
\end{align}
Here, $\beta$ is an inverse temperature parameter and $\delta(c\in\KKn)$ denotes the Iverson bracket, which is one if $c\in\KKn$ and zero otherwise. The sets $\KKn$ contain for each data point the $C'$ most relevant mixture component indices (with $C'\ll{}C$).
In the variational EM formulation employed by the v-MFA-GL algorithm, the sets $\KKn$ are provided naturally, as they are inferred jointly with the model parameters as part of the used variational optimization.

\subsubsection{Component-to-Label Assignments}
\label{sec:component_to_label_assignments}

Given the data-to-component assignments $\bZ$, the next step of the v-MFA-GL algorithm is to infer the relationship between each mixture component and the label classes.
To this end, a component-to-label assignment matrix $\bAl$ is introduced.
These assignments are obtained by minimizing an objective function that balances two competing objectives (see Eq. (6) in \cite{SalwigEtAl2026b}).
First, the predicted class assignments should be consistent with the provided initial labels.
Second, the assignments should vary smoothly across neighboring mixture components, such that strongly connected mixture components are enforced to have similar label class distributions.
These relationships between components are captured by a sparse graph, constructed based on the data-to-component assignments $\bZ$ introduced in \cref{eq:annealed_joints}.

For further details on learning MFA-based data densities and component-to-label assignments, see \cref{appendix:learning_and_inference}.

\subsection{Inductive and Ensemble-based Inference}
\label{sec:inductive_and_ensemble}

In semi-SL, two different learning scenarios are commonly distinguished: {\em transductive} and {\em inductive} inference.
GSSL methods (including v-MFA-GL) are generally transductive, i.e., the model has access to the unlabeled test data during training.
In contrast, in the inductive setting, the model is trained without access to the unlabeled test data and must therefore generalize to previously unseen data points.
The inductive setting is the default for state-of-the-art, semi-SL image classification.

To enable direct comparison to state-of-the-art semi-SL approaches (e.g., \cite{HeEtAl2025,ZhaoEtAl2025,YannEtAl2025}),
we first define an approach based on v-MFA-GL that is applicable to unseen test data.
In general, it is challenging to change transductive GSSL methods to be applicable in the inductive setting, as they typically infer labels for unlabeled data within a given graph constructed from both labeled and unlabeled data.
However, v-MFA-GL relies on the learned data density for graph construction and label propagation, rather than directly on pairwise relationships between individual data points, which makes the change to inductive inference possible.
Concretely, we retain the density model (parameters $\bTheta$) and the component-to-label assignment matrix $\bAl$ learned from the training data. During test time, we then only recompute the data-to-component assignment matrix $\bZ$ in analogy to \cref{eq:annealed_joints}.
After training, the learned density model parameters $\bTheta$ are readily available.
However, the variational parameters $\KKn$ were computed individually for each training data point.
Therefore, the variational parameters have to be recomputed for the test data, which we denote by $\KKn^{\mathrm{test}}$.
In contrast to the training phase, where the $\KKn$ sets have to be recomputed in each iteration (see \cref{sec:learning}), the sets $\KKn^{\mathrm{test}}$ only need to be computed once at inference time.
We can therefore (and in contrast to \citep[][]{SalwigEtAl2026b}) compute exact (non-approximate) posteriors for the test data and select the $C'$ components with the highest posterior probabilities for each test data point as follows
\begin{align}
    \KKn^{\mathrm{test}} & = \{c \mid p(c\,|\,\bxn^{\mathrm{test}},\bTheta) \ \mbox{ is among the $C'$ largest}\}.
    \label{eq:Kn_test}
\end{align}
Using $\KKn^{\mathrm{test}}$, we can compute the data-to-cluster assignment matrix in analogy to \cref{eq:annealed_joints}:
\begin{align}
    Z_{nc}^{\mathrm{test}} & =  \frac{p(c\,|\,\bxn^{\mathrm{test}},\bTheta)^{\beta}}{\sum_{c'\in \KKn^{\mathrm{test}}}p(c'\,|\,\bxn^{\mathrm{test}},\bTheta)^{\beta}}\, \delta(c\in \KKn^{\mathrm{test}}),
    \label{eq:transtest} 
\end{align}
where $\bTheta$ was learned in the training phase, and $\beta$ is also kept unchanged compared to the training phase.

Given the data-to-component assignment matrix $\bZ^{\mathrm{test}}$ and the component-to-label matrix $ \bAl$ learned during training, we can finally compute the data-to-label assignment matrix $\bP$ of a test data point $\bxn^{\mathrm{test}}$: 
\begin{gather}
    \label{eq:softtestlabels}
    \bP_{nk} = \frac{(\bZ^{\mathrm{test}} \bAl)_{nk}}{\lambda_k},
\end{gather}
where $\lambda_k$ is given by the sum of the entries of the $k$-th column of the matrix $\bZ^{\mathrm{test}} \bAl$ (following \cite{SalwigEtAl2026b}).

\begin{figure}[htb]
    \centering
    \includegraphics[width=0.4\linewidth]{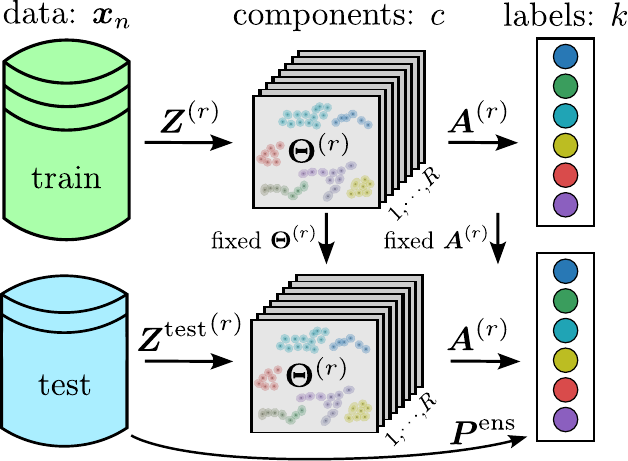}
    \caption{Each ensemble member is an MFA with $C$ components and parameters $\bTheta^{(r)}$. During training, $\bZ^{(r)}$ links data points to components, and $\bAl^{(r)}$ links components to labels. With fixed $\bTheta^{(r)}$, ${\bZ^{\mathrm{test}}}^{(r)}$ links test data points to components, while $\bAl^{(r)}$ is unchanged. Aggregating across members, $\bP^{\mathrm{ens}}$ combines all ${\bZ^{\mathrm{test}}}^{(r)}$ and $\bAl^{(r)}$ to map test data to labels.
    }
    \label{fig:Z-A-and-P}
\end{figure}

In addition to defining an inductively applicable GSSL method, we now further exploit the density learning basis of v-MFA-GL. Since different parameter initializations usually yield different density models, we can combine multiple MFA density models into an ensemble.
Specifically, we employ an ensemble of $R$ density models $\bTheta^{(1)}, \bTheta^{(2)},\ldots, \bTheta^{(R)}$, together with the corresponding component-to-class assignment matrices $\bAl^{(1)}, \bAl^{(2)},\ldots, \bAl^{(R)}$.
Each ensemble member $(\bTheta^{(r)},\bAl^{(r)})$ is obtained by independently executing the learning algorithm described in \cref{sec:learning}, with a different parameter initialization for each run.
The ensemble-based training procedure is summarized in \cref{alg:divagl_training} and illustrated graphically in \Cref{fig:Z-A-and-P}.

\begin{algorithm}[t]
    \caption{Training}
    \label{alg:divagl_training}
    \begin{algorithmic}[1]
        \Require Trainset $\mathcal{X}^{\mathrm{train}}$ and initial labelset $\mathcal{Y}$.

        \State Compute $\bxn^{\mathrm{emb}} = f_{\phi}(\bxn^{\mathrm{img}}) \,\, \forall \,\,  \bxn^{\mathrm{img}} \in \mathcal{X}^{\mathrm{train}}$.
        \vspace{0.25em}
        \For{$r = 1$ to $R$}
        \vspace{0.25em}
        \State Train an MFA with parameters $\bTheta^{(r)}$ using
        \Statex variational EM on $\bx_{1:N}^{\mathrm{emb}}$.
        \State Compute $\bAl^{({r})}$.
        \EndFor
        \vspace{0.3em}
        \State \Return $\bTheta^{(1:R)}$ and $\bAl^{(1:R)}$
    \end{algorithmic}
\end{algorithm}
\begin{algorithm}[t]
    \caption{Inference}
    \label{alg:divagl_inference}
    \begin{algorithmic}[1]
        \Require Testset $\mathcal{X}^{\mathrm{test}}$, $\bTheta^{(1:R)}$ and $\bAl^{(1:R)}$.

        \State Compute $\bxn^{\mathrm{emb}} = f_{\phi}(\bxn^{\mathrm{img}}) \,\, \forall \,\,  \bxn^{\mathrm{img}} \in \mathcal{X}^{\mathrm{test}}$.
        \vspace{0.25em}
        \For{$r = 1$ to $R$}
        \vspace{0.3em}
        \State Compute ${\bZ^{\mathrm{test}}}^{(r)}$ using $\bTheta^{(r)}$, \cref{eq:Kn_test,eq:transtest}.
        \State Compute $\bP^{(r)}$ using ${\bZ^{\mathrm{test}}}^{(r)}$ and \cref{eq:softtestlabels}.
        \EndFor
        \vspace{0.3em}
        \State Compute $\bP^{\mathrm{ens}}$ using \cref{eq:avg_soft_labels}.
        \State Predict the labels using \cref{eq:label_prediction_normalized}.

    \end{algorithmic}
\end{algorithm}

Based on the resulting density models $\bTheta^{(r)}$ and component-to-class assignment matrices $\bAl^{(r)}$, we compute the corresponding data-to-label assignment matrices $\bP^{(r)}$ according to \cref{eq:softtestlabels}; and the predictions are aggregated by averaging $\bP^{(r)}$ across all ensemble members as follows
\begin{align}
    \label{eq:avg_soft_labels}
    \bP^{\mathrm{ens}} & = \frac{1}{R} \sum_{r=1}^{R} \bP^{(r)}.
\end{align}
This averaging can be seen as a form of decision level or late fusion \cite{AtreyEtAl2010} (see \cref{fig:Z-A-and-P} for illustration).
Finally, the labels $y_n$ for the testset can be inferred from the data-to-label assignment matrix by
\begin{align}
    \label{eq:label_prediction_normalized}
    y_{n} & = \myargmax{k \in \{1,...,K\}}  \bP^{\mathrm{ens}}_{nk}.
\end{align}
The ensemble-based inference procedure is summarized in \cref{alg:divagl_inference}.

\section{Results}
\label{sec:results}

We evaluate \divaens{} on four widely used benchmarks: CIFAR-10, CIFAR-100 \cite{CIFAR10}, STL-10 \cite{STL10}, and ImageNet-1k \cite{IMAGENET}.
For details about the datasets, we refer to \cref{appendix:datasets}.
We compare the performance of \divaens{} against a broad range of established semi-SL methods, as reported in \cref{tab:results_cifar10_cifar100_stl10,tab:results_imagenet}.
Our goal is to assess the performance of \divaens{} in low-label regimes when only one or a few labels per class are available.
However, evaluations with only one or two labels per class remain relatively scarce in the existing literature.
Instead, existing semi-SL evaluations mostly consider settings with larger numbers of labeled examples.
For instance, on ImageNet-1k, commonly considered settings include approximately $13$, $64$ and $128$ labeled examples per class.
These settings correspond to annotation efforts involving approximately \num{12811}, \num{64058}, and \num{128116} labeled data points, respectively.
To allow for more comparisons with existing methods, we also consider these settings, although the latter two in particular go beyond our primary focus on low-label regimes.

For a given dataset, we use \divaens{} with the same hyperparameter setting across all evaluated label sizes.
Details on the choice of the hyperparameters are given in \cref{appendix:algorithms}.
To obtain statistically meaningful performance estimates, we proceed analogously to previous approaches: we randomly sampled $N_l$ data points from the training set, ensuring an approximately equal number of labels per class, and removed label information from all remaining data points.
We then trained \divaens{} using these $N_l$ labels and evaluated it on the test set as described in \cref{sec:inductive_and_ensemble}.
Unless stated otherwise, we performed $100$ independent runs for each dataset and label size, each using a different random selection of labeled data points (label seeds).
In line with the literature, we then report the mean classification Top-1 error rate and its standard deviation across the $100$ runs.
Additionally, we compare \divaens{}'s performance with that of several semi-SL approaches using the Top-5 test error rate on ImageNet-1k in \cref{appendix:top5}.

\subsection{Comparison with SOTA Methods}
\label{sec:quality}

\Cref{tab:results_cifar10_cifar100_stl10} presents the classification results on CIFAR-10, CIFAR-100, and STL-10, while \cref{tab:results_imagenet} reports the results on ImageNet-1k.
Additionally, \cref{tab:error_rates_large} in \cref{appendix:top5} provides a comparison of the methods listed in \cref{tab:results_cifar10_cifar100_stl10} for larger numbers of labels (100 and 400 labels per class).
In the following, we discuss the results in detail.

\begin{table*}[htb]
    \caption{
        Error rates (in \%) of the benchmark methods and our proposed methods across varying numbers of labeled data points on CIFAR-10, CIFAR-100, and STL-10. \diva{} corresponds to $R=1$.  Results for the benchmark methods are primarily taken from \cite{ZhaoEtAl2025}, \cite{YannEtAl2025}, or the respective original publications, while the results for 1 and 2 labels per class are taken from \cite{WangEtAl2023a,GuiEtAl2022,KimEtAl2022,YangEtAl2026}.
    }
    \label{tab:results_cifar10_cifar100_stl10}
    \centering
    \resizebox{\linewidth}{!}{
        \begin{tabular}{l l r@{$\,\pm\,$}l r@{$\,\pm\,$}l  r@{$\,\pm\,$}l  r@{$\,\pm\,$}l | r@{$\,\pm\,$}l r@{$\,\pm\,$}l r@{$\,\pm\,$}l r@{$\,\pm\,$}l | r@{$\,\pm\,$}l r@{$\,\pm\,$}l r@{$\,\pm\,$}l r@{$\,\pm\,$}l }
            \toprule
            \multirow{3}{*}{Algorithm} &                      & \multicolumn{8}{c|}{CIFAR-10}       & \multicolumn{8}{c|}{CIFAR-100}       & \multicolumn{8}{c}{STL-10}                                                                                                                                                                                                                                                                                                                                                                                                                                                                                                                            \\
            \cmidrule(lr){3-10} \cmidrule(lr){11-18} \cmidrule(lr){19-26}
                                       &                      & \multicolumn{2}{c}{$10$}            & \multicolumn{2}{c}{$20$}             & \multicolumn{2}{c}{$40$}             & \multicolumn{2}{c|}{$250$}             & \multicolumn{2}{c}{$100$}           & \multicolumn{2}{c}{$200$}            & \multicolumn{2}{c}{$400$}            & \multicolumn{2}{c|}{$2500$}            & \multicolumn{2}{c}{$10$}            & \multicolumn{2}{c}{$20$}             & \multicolumn{2}{c}{$40$}             & \multicolumn{2}{c}{$250$}                                                                                                                                                            \\
            \cmidrule(lr){3-4} \cmidrule(lr){5-6} \cmidrule(lr){7-8} \cmidrule(lr){9-10} \cmidrule(lr){11-12} \cmidrule(lr){13-14} \cmidrule(lr){15-16} \cmidrule(lr){17-18} \cmidrule(lr){19-20} \cmidrule(lr){21-22} \cmidrule(lr){23-24} \cmidrule(lr){25-26}
                                       &                      & \multicolumn{2}{c}{$1$ label/class} & \multicolumn{2}{c}{$2$ labels/class} & \multicolumn{2}{c}{$4$ labels/class} & \multicolumn{2}{c|}{$25$ labels/class} & \multicolumn{2}{c}{$1$ label/class} & \multicolumn{2}{c}{$2$ labels/class} & \multicolumn{2}{c}{$4$ labels/class} & \multicolumn{2}{c|}{$25$ labels/class} & \multicolumn{2}{c}{$1$ label/class} & \multicolumn{2}{c}{$2$ labels/class} & \multicolumn{2}{c}{$4$ labels/class} & \multicolumn{2}{c}{$25$ labels/class}                                                                                                                                                \\
            \midrule
            $\pi$-model                & \cite{LaineEtAl2017} & $79.18$                             & $1.11$                               & \multicolumn{2}{c}{--}               & $76.35$                                & $1.69$                              & $48.73$                              & $1.07$                               & \multicolumn{2}{c}{--}                 & \multicolumn{2}{c}{--}              & $87.67$                              & $0.79$                               & $56.40$                               & $0.69$  & \multicolumn{2}{c}{--} & \multicolumn{2}{c}{--} & $74.89$ & $0.57$ & $52.20$ & $2.11$                                              \\Pseudo-Labeling&\cite{LeeEtAl2013}&$80.21$&$0.55$&\multicolumn{2}{c}{--}&$75.95$&$1.86$&$51.12$&$2.91$&\multicolumn{2}{c}{--}&\multicolumn{2}{c}{--}&$88.18$&$0.89$&$55.37$&$0.48$&\multicolumn{2}{c}{--}&\multicolumn{2}{c}{--}&$74.02$&$0.47$&$51.90$&$1.87$\\MeanTeacher&\cite{TarvainenEtAl2017}&$76.37$&$0.44$&$82.50$&$1.16$&$72.42$&$2.10$&$37.56$&$4.90$&$94.83$&$2.52$&$91.74$&$3.43$&$79.96$&$0.53$&$44.37$&$0.60$&$88.95$&$6.45$&$84.01$&$6.45$&$72.90$&$0.83$&$49.30$&$2.09$\\VAT&\cite{MiyatoEtAl2019}&$79.81$&$1.17$&\multicolumn{2}{c}{--}&$78.58$&$2.78$&$28.87$&$3.62$&\multicolumn{2}{c}{--}&\multicolumn{2}{c}{--}&$83.60$&$4.21$&$46.20$&$0.80$&\multicolumn{2}{c}{--}&\multicolumn{2}{c}{--}&$73.33$&$0.47$&$57.78$&$1.47$\\MixMatch&\cite{BerthelotEtAl2019}&$65.76$&$7.06$&$73.55$&$8.17$&$35.18$&$3.87$&$13.00$&$0.80$&$87.15$&$2.21$&$78.44$&$4.84$&$64.91$&$3.34$&$39.29$&$0.13$&$89.06$&$5.18$&$78.52$&$3.17$&$49.84$&$0.58$&$32.05$&$1.16$\\ReMixMatch&\cite{BerthelotEtAl2020}&$20.77$&$7.48$&\multicolumn{2}{c}{--}&$8.13$&$0.58$&$6.34$&$0.22$&$73.82$&$3.79$&$64.10$&$3.66$&$41.60$&$1.48$&$25.72$&$0.07$&$69.14$&$10.80$&$54.42$&$8.36$&$27.87$&$3.85$&$11.14$&$0.52$\\UDA&\cite{XieEtAl2020}&$34.53$&$10.69$&$16.47$&$8.05$&$10.01$&$3.34$&$5.23$&$0.08$&$75.04$&$2.22$&$62.24$&$0.74$&$45.48$&$0.37$&$27.51$&$0.28$&\multicolumn{2}{c}{--}&\multicolumn{2}{c}{--}&$40.09$&$4.03$&$10.11$&$1.15$\\FixMatch&\cite{SohnEtAl2020}&$24.79$&$7.65$&$15.84$&$9.27$&$12.66$&$4.49$&$4.95$&$0.10$&$68.90$&$2.29$&$56.78$&$1.87$&$45.38$&$2.07$&$27.71$&$0.42$&$57.92$&$6.24$&$45.24$&$5.44$&$38.19$&$4.76$&$8.64$&$0.84$\\FixMatch+Sel+Reg&\cite{KimEtAl2022}&$29.13$&$7.35$&$11.80$&$4.29$&$8.48$&$2.81$&$5.57$&$0.62$&$72.03$&$1.12$&$61.04$&$1.42$&$51.99$&$1.72$&$34.79$&$0.49$&$62.09$&$6.66$&$39.00$&$15.87$&$25.55$&$13.50$&\multicolumn{2}{c}{--}\\Dash&\cite{XuEtAl2021}&$27.28$&$14.09$&\multicolumn{2}{c}{--}&$9.29$&$3.28$&$5.16$&$0.28$&\multicolumn{2}{c}{--}&\multicolumn{2}{c}{--}&$44.82$&$0.96$&$27.15$&$0.22$&\multicolumn{2}{c}{--}&\multicolumn{2}{c}{--}&$42.00$&$4.94$&$10.50$&$1.37$\\MPL&\cite{PhamEtAl2021}&$23.55$&$6.01$&\multicolumn{2}{c}{--}&$6.62$&$0.91$&$5.76$&$0.24$&\multicolumn{2}{c}{--}&\multicolumn{2}{c}{--}&$46.26$&$1.84$&$27.71$&$0.19$&\multicolumn{2}{c}{--}&\multicolumn{2}{c}{--}&$35.97$&$4.14$&$9.90$&$0.96$\\CoMatch&\cite{LiEtAl2021}&$34.90$&$7.81$&$11.74$&$8.29$&$6.51$&$1.18$&$5.35$&$0.14$&$72.46$&$4.25$&$63.02$&$2.17$&$53.41$&$2.36$&$29.78$&$0.11$&$70.89$&$9.31$&$49.80$&$7.57$&$13.74$&$4.20$&$7.63$&$0.94$\\CRMatch&\cite{FanEtAl2023}&\multicolumn{2}{c}{--}&\multicolumn{2}{c}{--}&$13.62$&$2.62$&$4.61$&$0.17$&\multicolumn{2}{c}{--}&\multicolumn{2}{c}{--}&$37.76$&$1.45$&$24.13$&$0.16$&\multicolumn{2}{c}{--}&\multicolumn{2}{c}{--}&$33.73$&$1.17$&$14.87$&$5.09$\\FlexMatch&\cite{ZhangEtAl2021}&$13.85$&$12.04$&$5.38$&$0.15$&$4.97$&$0.06$&$4.98$&$0.09$&$68.50$&$3.61$&$61.95$&$2.66$&$40.73$&$1.44$&$26.17$&$0.18$&$58.83$&$6.20$&$45.70$&$5.65$&$29.12$&$5.04$&$9.85$&$1.35$\\Less&\cite{LucasEtAl2022}&$35.60$&$10.90$&\multicolumn{2}{c}{--}&$6.80$&$2.10$&$5.00$&$0.80$&$71.80$&$3.00$&$57.50$&$3.20$&$48.70$&$2.40$&\multicolumn{2}{c|}{--}&$65.75$&$7.19$&$51.02$&$5.19$&$34.40$&$5.00$&$21.90$&$2.20$\\SCMatch&\cite{GuiEtAl2022}&$23.24$&$6.78$&$11.51$&$3.26$&$5.81$&$0.41$&$5.46$&$0.27$&$62.50$&$1.72$&$54.38$&$1.39$&\multicolumn{2}{c}{--}&\multicolumn{2}{c|}{--}&$47.49$&$3.20$&$42.02$&$3.18$&\multicolumn{2}{c}{--}&\multicolumn{2}{c}{--}\\AdaMatch&\cite{BerthelotEtAl2022}&\multicolumn{2}{c}{--}&\multicolumn{2}{c}{--}&$5.09$&$0.21$&$5.13$&$0.05$&\multicolumn{2}{c}{--}&\multicolumn{2}{c}{--}&$38.08$&$1.35$&$26.66$&$0.33$&\multicolumn{2}{c}{--}&\multicolumn{2}{c}{--}&$19.95$&$5.17$&$8.59$&$0.43$\\SimMatch&\cite{ZhengEtAl2022}&$15.81$&$10.36$&\multicolumn{2}{c}{--}&$5.38$&$0.01$&$5.36$&$0.08$&\multicolumn{2}{c}{--}&\multicolumn{2}{c}{--}&$39.32$&$0.72$&$26.21$&$0.37$&\multicolumn{2}{c}{--}&\multicolumn{2}{c}{--}&$16.98$&$4.24$&$8.27$&$0.40$\\SimMatchV2&\cite{ZhengEtAl2023}&\multicolumn{2}{c}{--}&\multicolumn{2}{c}{--}&$4.90$&$0.16$&$5.04$&$0.09$&\multicolumn{2}{c}{--}&\multicolumn{2}{c}{--}&$36.68$&$0.86$&$26.66$&$0.38$&\multicolumn{2}{c}{--}&\multicolumn{2}{c}{--}&$15.85$&$2.62$&$7.54$&$0.81$\\FreeMatch&\cite{WangEtAl2023a}&$8.07$&$4.24$&\multicolumn{2}{c}{--}&$4.90$&$0.12$&$4.88$&$0.09$&\multicolumn{2}{c}{--}&\multicolumn{2}{c}{--}&$39.52$&$0.01$&$26.22$&$0.08$&\multicolumn{2}{c}{--}&\multicolumn{2}{c}{--}&$28.50$&$5.41$&$9.29$&$1.24$\\SoftMatch&\cite{ChenEtAl2023}&\multicolumn{2}{c}{--}&\multicolumn{2}{c}{--}&$5.11$&$0.14$&$4.96$&$0.09$&\multicolumn{2}{c}{--}&\multicolumn{2}{c}{--}&$37.60$&$0.24$&$26.39$&$0.38$&\multicolumn{2}{c}{--}&\multicolumn{2}{c}{--}&$22.23$&$3.82$&$9.18$&$0.63$\\SequenceMatch&\cite{NguyenEtAl2024a}&\multicolumn{2}{c}{--}&\multicolumn{2}{c}{--}&$4.80$&$0.01$&$4.75$&$0.05$&\multicolumn{2}{c}{--}&\multicolumn{2}{c}{--}&$37.86$&$1.07$&$25.99$&$0.22$&\multicolumn{2}{c}{--}&\multicolumn{2}{c}{--}&$15.45$&$1.40$&$12.78$&$0.76$\\EPASS&\cite{NguyenEtAl2024b}&$22.69$&$4.31$&\multicolumn{2}{c}{--}&$5.55$&$0.21$&$5.31$&$0.13$&\multicolumn{2}{c}{--}&\multicolumn{2}{c}{--}&$38.88$&$0.24$&$25.68$&$0.33$&\multicolumn{2}{c}{--}&\multicolumn{2}{c}{--}&$9.15$&$3.25$&$6.27$&$0.03$\\Super-SST&\cite{ZhaoEtAl2025}&\multicolumn{2}{c}{--}&\multicolumn{2}{c}{--}&$9.59$&$0.32$&$3.37$&$0.22$&\multicolumn{2}{c}{--}&\multicolumn{2}{c}{--}&$35.50$&$0.58$&$18.51$&$0.36$&\multicolumn{2}{c}{--}&\multicolumn{2}{c}{--}&$7.33$&$0.31$&$1.59$&$0.12$\\Semi-SST&\cite{ZhaoEtAl2025}&\multicolumn{2}{c}{--}&\multicolumn{2}{c}{--}&$6.35$&$0.28$&$2.42$&$0.13$&\multicolumn{2}{c}{--}&\multicolumn{2}{c}{--}&$31.39$&$0.47$&$16.62$&$0.28$&\multicolumn{2}{c}{--}&\multicolumn{2}{c}{--}&$3.92$&$0.20$&$1.40$&$0.10$\\SelfSAGCN&\cite{YangEtAl2021}&$34.20$&$0.70$&$28.80$&$0.90$&\multicolumn{2}{c}{--}&\multicolumn{2}{c|}{--}&\multicolumn{2}{c}{--}&\multicolumn{2}{c}{--}&\multicolumn{2}{c}{--}&\multicolumn{2}{c|}{--}&$7.90$&$0.20$&$5.70$&$0.30$&\multicolumn{2}{c}{--}&\multicolumn{2}{c}{--}\\APIMatch&\cite{WangEtAl2026}&\multicolumn{2}{c}{--}&\multicolumn{2}{c}{--}&$4.84$&$0.15$&$4.75$&$0.07$&\multicolumn{2}{c}{--}&\multicolumn{2}{c}{--}&$36.47$&$1.07$&$23.67$&$0.48$&\multicolumn{2}{c}{--}&\multicolumn{2}{c}{--}&$18.47$&$0.65$&$7.23$&$0.37$\\BidMatch&\cite{YangEtAl2026}&$6.45$&$1.11$&\multicolumn{2}{c}{--}&$4.78$&$0.05$&$4.71$&$0.04$&\multicolumn{2}{c}{--}&\multicolumn{2}{c}{--}&$36.27$&$0.63$&$25.91$&$0.33$&\multicolumn{2}{c}{--}&\multicolumn{2}{c}{--}&$13.75$&$1.45$&\multicolumn{2}{c}{--}\\SemiOccam&\cite{YannEtAl2025}&\multicolumn{2}{c}{--}&\multicolumn{2}{c}{--}&$3.51$&$0.12$&$3.47$&$0.17$&\multicolumn{2}{c}{--}&\multicolumn{2}{c}{--}&$26.59$&$1.02$&$22.19$&$0.81$&\multicolumn{2}{c}{--}&\multicolumn{2}{c}{--}&$4.57$&$0.24$&$4.43$&$0.08$\\
            \midrule
            \diva{} (ViT-L)            &                      & $2.30$                              & $2.96$                               & $1.45$                               & $0.14$                                 & $1.41$                              & $0.10$                               & $1.38$                               & $0.09$                                 & $22.70$                             & $1.96$                               & $17.09$                              & $0.94$                                & $14.74$ & $0.51$                 & $12.13$                & $0.22$  & $1.80$ & $2.33$  & $1.14$ & $0.53$ & $1.06$ & $0.35$ & $0.89$ & $0.18$ \\\diva{} (ViT-H+)&&$1.93$&$2.65$&$1.07$&$0.65$&$0.96$&$0.21$&$0.92$&$0.09$&$19.11$&$2.20$&$14.26$&$0.89$&$12.32$&$0.49$&$10.02$&$0.20$&$12.33$&$4.74$&$8.12$&$2.82$&$5.96$&$1.88$&$2.33$&$0.55$\\\divaens{} (ViT-L)&&$2.02$&$2.54$&$1.29$&$0.09$&$1.28$&$0.05$&$1.24$&$0.06$&$20.50$&$1.94$&$15.23$&$0.83$&$13.06$&$0.45$&$10.70$&$0.18$&$\boldsymbol{1.44}$&$\boldsymbol{2.19}$&$\boldsymbol{0.92}$&$\boldsymbol{0.32}$&$\boldsymbol{0.89}$&$\boldsymbol{0.26}$&$\boldsymbol{0.75}$&$\boldsymbol{0.14}$\\\divaens{} (ViT-H+)&&$\boldsymbol{1.33}$&$\boldsymbol{2.06}$&$\boldsymbol{0.87}$&$\boldsymbol{0.12}$&$\boldsymbol{0.81}$&$\boldsymbol{0.06}$&$\boldsymbol{0.80}$&$\boldsymbol{0.06}$&$\boldsymbol{17.03}$&$\boldsymbol{2.07}$&$\boldsymbol{12.78}$&$\boldsymbol{0.79}$&$\boldsymbol{11.05}$&$\boldsymbol{0.43}$&$\boldsymbol{9.09}$&$\boldsymbol{0.18}$&$9.03$&$4.23$&$5.23$&$1.85$&$3.83$&$1.30$&$1.65$&$0.40$\\
            \bottomrule
        \end{tabular}
    }
\end{table*}
The results in \cref{tab:results_cifar10_cifar100_stl10} show that \divaens{} consistently outperforms the competing methods on CIFAR-10 and CIFAR-100 across all considered numbers of labels, regardless of whether ViT-L/16 or ViT-H+/16 was used as the backbone.
Concretely, \divaens{} achieves error rates that are less than half those of the previous state-of-the-art.

On CIFAR-10, \divaens{} (with ViT-H+/16 as backbone) achieves an average error rate below \SI{1}{\%} down to two labeled data points per class. Notably, with just one labeled data point per class, \divaens{} achieves an error rate of \SI{1.33}{\%} (and a median of \SI{0.92}{\%}, see \cref{fig:single}).
These error rates are lower than those of all other methods trained with four labels per class (see \cref{tab:error_rates_large} in \cref{appendix:top5}).

Also for STL-10, \divaens{} (with ViT-L/16 backbone) shows substantially lower error rates than previous methods.
In particular, \divaens{} achieves an average error rate below \SI{1}{\%} with as few as two labeled data points per class. By comparison, none of the competing methods achieves an error rate below \SI{1}{\%}, even if they are trained with up to 100 labeled data points per class (see \cref{tab:error_rates_large} in \cref{appendix:top5}).
The performance of \divaens{} with ViT-H+/16 as backbone remains competitive with other approaches, but is notably less competitive than \divaens{} with ViT-L. This shows that larger DNNs for embeddings are not
necessarily resulting in better embeddings for semi-SL learning (although larger ViTs in general tend to result in stronger performance).

We remark that the embedding component of \divaens{} and its underlying backbone can also have a substantial influence on performance, as expected.
We provide extensive additional results comparing \divaens{} with other methods using DINOv3 or DINOv2 with identical backbones in \cref{appendix:other_methods}.
Moreover, \cref{appendix:alternative_backbones} investigates the performance of \divaens{} across different backbones.

In general, and independently of the used backbone, the self-supervised training procedure of DINOv3 primarily focuses on learning visual representations.
However, image content that requires character recognition, such as written text, is generally less well represented (see, e.g., the discussion of optical character recognition in \cite{SimeoniEtAl2026}).
Consequently, datasets such as SVHN, which primarily consist of images of individual digits, are not well suited to DINOv3 (or DINOv2) embeddings.
This severely limits the performance of the GSSL approach and, consequently, results in poor performance of \divaens{} on SVHN.

\begin{table}[htb]
    \caption{Error rates (in \%) of the benchmark methods and our proposed methods on ImageNet-1k for varying numbers of labeled data points. \diva{} corresponds to $R=1$. Results for the benchmark methods are primarily taken from \cite{HeEtAl2025}, \cite{ZhaoEtAl2025}, or the respective original publications. Results for 1000, 2000, and 5000 labeled data points are taken from \cite{YouEtAl2023}.}
    \label{tab:results_imagenet}
    \centering
    \resizebox{0.7\linewidth}{!}{  
        \begin{tabular}{l l c R{3.6em}@{$\,\pm\,$}L{3.6em} R{3.6em}@{$\,\pm\,$}L{3.6em} R{3.6em}@{$\,\pm\,$}L{3.6em} }
            \toprule
            \multirow{3}{*}{Algorithm} &                     & \multirow{3}{*}{Backbone} & \multicolumn{6}{c}{ImageNet-1k}                                                                                                               \\
            \cmidrule(lr){4-9}
                                       &                     &                           & \multicolumn{2}{c}{$1000$}          & \multicolumn{2}{c}{$2000$}           & \multicolumn{2}{c}{$5000$}                                       \\
            \cmidrule(lr){4-5} \cmidrule(lr){6-7} \cmidrule(lr){8-9}
                                       &                     &                           & \multicolumn{2}{c}{$1$ label/class} & \multicolumn{2}{c}{$2$ labels/class} & \multicolumn{2}{c}{$5$ labels/class}                             \\
            \midrule
            iBOT+LinearProbe           & \cite{ZhouEtAl2021} & ViT-B/16                  & $53.90$                             & $0.30$                               & $43.80$                              & $0.70$ & $35.30$ & $0.30$ \\DINO+LinearProbe&\cite{CaronEtAl2021a}&ViT-B/8&$54.20$&$0.50$&$44.10$&$0.60$&$35.40$&$0.20$\\MAE+FineTuning&\cite{HeEtAl2022}&ViT-H/14&$88.40$&$0.40$&$81.40$&$0.20$&$67.20$&$0.20$\\MSN+LinearProbe&\cite{AssranEtAl2022}&ViT-L/7&$42.90$&$0.60$&$33.60$&$0.60$&$27.90$&$0.20$\\DPT&\cite{YouEtAl2023}&ViT-B/4&\multicolumn{2}{c}{$41.40$}&\multicolumn{2}{c}{$30.50$}&\multicolumn{2}{c}{$25.60$}\\
            \midrule
            \diva{}                    &                     & ViT-H+/16                 & $30.94$                             & $0.72$                               & $24.44$                              & $0.42$ & $20.35$ & $0.21$ \\\divaens{}&&ViT-H+/16&$\boldsymbol{30.12}$&$\boldsymbol{0.74}$&$\boldsymbol{23.83}$&$\boldsymbol{0.40}$&$\boldsymbol{19.89}$&$\boldsymbol{0.21}$\\
            \bottomrule
        \end{tabular}
    }
    \par\vspace{0.5em}
    \centering
    \resizebox{0.7\linewidth}{!}{  
        \begin{tabular}{l l c R{3.2em}@{$\,\pm\,$}L{3.2em} R{3.2em}@{$\,\pm\,$}L{3.2em} R{3.2em}@{$\,\pm\,$}L{3.2em} }
            \toprule
            \multirow{3}{*}{Algorithm} &                             & \multirow{3}{*}{Backbone} & \multicolumn{6}{c}{ImageNet-1k}                                                                                                                                                            \\
            \cmidrule(lr){4-9}
                                       &                             &                           & \multicolumn{2}{c}{$12811\,(1\%)$}             & \multicolumn{2}{c}{$64058\, (5\%)$}            & \multicolumn{2}{c}{$128116\,(10\%)$}                                                     \\
            \cmidrule(lr){4-5} \cmidrule(lr){6-7} \cmidrule(lr){8-9}
                                       &                             &                           & \multicolumn{2}{c}{$\approx\!13$ labels/class} & \multicolumn{2}{c}{$\approx\!64$ labels/class} & \multicolumn{2}{c}{$\approx\!128$ labels/class}                                          \\
            \midrule
            UDA                        & \cite{XieEtAl2020}          & ResNet-50                 & \multicolumn{2}{c}{--}                         & \multicolumn{2}{c}{--}                         & \multicolumn{2}{c}{$31.22$}                                                              \\
            MPL                        & \cite{PhamEtAl2021}         & ResNet-50                 & \multicolumn{2}{c}{--}                         & \multicolumn{2}{c}{--}                         & \multicolumn{2}{c}{$26.11$}                                                              \\
            EMAN                       & \cite{CaiEtAl2021}          & ResNet-50                 & \multicolumn{2}{c}{$37.00$}                    & \multicolumn{2}{c}{--}                         & \multicolumn{2}{c}{$26.00$}                                                              \\
            FixMatch                   & \cite{SohnEtAl2020}         & ResNet-50                 & \multicolumn{2}{c}{--}                         & \multicolumn{2}{c}{$32.17$}                    & \multicolumn{2}{c}{$28.26$}                                                              \\
            CoMatch                    & \cite{LiEtAl2021}           & ResNet-50                 & \multicolumn{2}{c}{$34.00$}                    & \multicolumn{2}{c}{--}                         & \multicolumn{2}{c}{$26.40$}                                                              \\
            PAWS                       & \cite{AssranEtAl2021}       & ResNet-50                 & \multicolumn{2}{c}{$33.46$}                    & \multicolumn{2}{c}{$30.79$}                    & \multicolumn{2}{c}{$23.45$}                                                              \\
            FreeMatch                  & \cite{WangEtAl2023a}        & ResNet-50                 & \multicolumn{2}{c}{$44.58$}                    & \multicolumn{2}{c}{$29.89$}                    & \multicolumn{2}{c}{$25.50$}                                                              \\
            SoftMatch                  & \cite{ChenEtAl2023}         & ResNet-50                 & \multicolumn{2}{c}{--}                         & \multicolumn{2}{c}{$29.60$}                    & \multicolumn{2}{c}{$23.80$}                                                              \\
            SimMatch                   & \cite{ZhengEtAl2022}        & ResNet-50                 & \multicolumn{2}{c}{$32.80$}                    & \multicolumn{2}{c}{--}                         & \multicolumn{2}{c}{$25.60$}                                                              \\
            SimMatchV2                 & \cite{ZhengEtAl2023}        & ResNet-50                 & \multicolumn{2}{c}{$28.10$}                    & \multicolumn{2}{c}{--}                         & \multicolumn{2}{c}{$23.80$}                                                              \\
            Suave                      & \cite{FiniEtAl2023}         & ResNet-50                 & \multicolumn{2}{c}{$33.80$}                    & \multicolumn{2}{c}{--}                         & \multicolumn{2}{c}{$25.00$}                                                              \\
            SimCLRv2                   & \cite{ChenEtAl2020}         & ResNet-152                & \multicolumn{2}{c}{$23.35$}                    & \multicolumn{2}{c}{$21.77$}                    & \multicolumn{2}{c}{$19.10$}                                                              \\
            DINO+LinearProbe           & \cite{FiniEtAl2023}         & ViT-S/16                  & \multicolumn{2}{c}{$34.79$}                    & \multicolumn{2}{c}{$28.55$}                    & \multicolumn{2}{c}{$27.47$}                                                              \\
            DINOv2+LinearProbe         & \cite{RothenbergerEtAl2023} & ViT-L/14                  & \multicolumn{2}{c}{$21.90$}                    & \multicolumn{2}{c}{--}                         & \multicolumn{2}{c}{$17.10$}                                                              \\
            DINOv2+MLP                 & \cite{RothenbergerEtAl2023} & ViT-L/14                  & \multicolumn{2}{c}{$21.60$}                    & \multicolumn{2}{c}{--}                         & \multicolumn{2}{c}{$17.30$}                                                              \\
            SemiFormer                 & \cite{WengEtAl2022}         & ViT-S+Conv                & \multicolumn{2}{c}{--}                         & \multicolumn{2}{c}{$33.70$}                    & \multicolumn{2}{c}{$26.50$}                                                              \\
            DPT                        & \cite{YouEtAl2023}          & ViT-H                     & \multicolumn{2}{c}{$19.80$}                    & \multicolumn{2}{c}{$17.50$}                    & \multicolumn{2}{c}{$15.94$}                                                              \\
            Semi-ViT                   & \cite{CaiEtAl2022}          & ViT-H                     & \multicolumn{2}{c}{$19.53$}                    & \multicolumn{2}{c}{$16.80$}                    & \multicolumn{2}{c}{$15.73$}                                                              \\
            REACT                      & \cite{LiuEtAl2023}          & ViT-H                     & \multicolumn{2}{c}{$20.87$}                    & \multicolumn{2}{c}{$16.77$}                    & \multicolumn{2}{c}{$15.26$}                                                              \\
            Super-SST                  & \cite{ZhaoEtAl2025}         & ViT-H                     & \multicolumn{2}{c}{$19.70$}                    & \multicolumn{2}{c}{--}                         & \multicolumn{2}{c}{$15.20$}                                                              \\
            Semi-SST                   & \cite{ZhaoEtAl2025}         & ViT-H                     & \multicolumn{2}{c}{$19.30$}                    & \multicolumn{2}{c}{--}                         & \multicolumn{2}{c}{$15.10$}                                                              \\
            Semi-ViM-Base              & \cite{HeEtAl2025}           & ViM-B                     & \multicolumn{2}{c}{$18.10$}                    & \multicolumn{2}{c}{$16.75$}                    & \multicolumn{2}{c}{$14.60$}                                                              \\
            Co-Training                & \cite{RothenbergerEtAl2023} & CT (MLP)                  & \multicolumn{2}{c}{$19.90$}                    & \multicolumn{2}{c}{--}                         & \multicolumn{2}{c}{$14.90$}                                                              \\
            MCT                        & \cite{RothenbergerEtAl2023} & MCT (MLP)                 & \multicolumn{2}{c}{$19.30$}                    & \multicolumn{2}{c}{--}                         & \multicolumn{2}{c}{$\boldsymbol{14.20}$}                                                 \\
            \midrule
            \diva{}                    &                             & ViT-H+/16                 & $18.40$                                        & $0.12$                                         & $16.65$                                         & $0.08$              & $16.18$ & $0.07$ \\
            \divaens{}                 &                             & ViT-H+/16                 & $\boldsymbol{18.02}$                           & $\boldsymbol{0.11}$                            & $\boldsymbol{16.31}$                            & $\boldsymbol{0.07}$ & $15.85$ & $0.05$ \\
            \bottomrule
        \end{tabular}
    }
\end{table}
In contrast, the ImageNet-1k is again a dataset focused on (potentially intricate) visual objects.
For the low label regime, \divaens{} outperforms all previous approaches by a substantial margin.
With five labels per class, for instance, \divaens{} achieves an error rate that is five percentage points lower than the best previously reported result \cite{YouEtAl2023}.
With one label per class, the error rate of \divaens{} is even ten percentage points lower than that of the best previous approach.
For completeness, we also report classification performance in a setting with substantially more labels, where \divaens{} remains highly competitive (see \cref{tab:results_imagenet}, bottom).
At \SI{1}{\%} and \SI{5}{\%} labeled data, \divaens{} again achieves the lowest error rates among all approaches.
Also in terms of Top-5 error rates, \divaens{} remains highly competitive and achieves state-of-the-art performance with \num{12811} labels (see \cref{tab:error_rates_top5} in \cref{appendix:top5}). With \num{5000} labels, its Top-5 error rate is with $(5.25 \pm 0.09)\,\%$ even lower than those of all other comparison methods using \num{12811} labeled examples.

\subsection{The Limit of a Single Label per Class}

\begin{figure}[tb]
    \centering
    \includegraphics[width=0.9\linewidth]{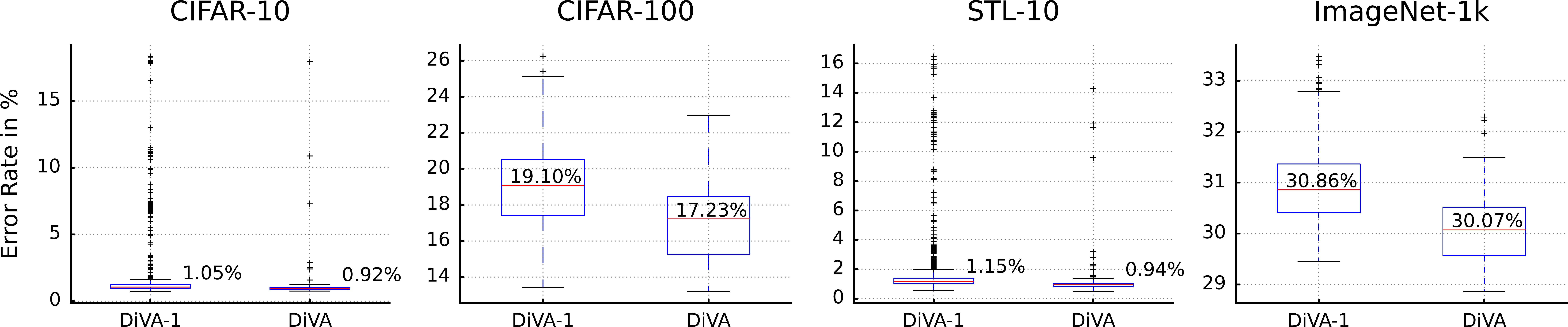}
    \caption{Boxplots showing the distribution of error rates (in \%) for \divaens{} in the single-label-per-class setting. \diva{} corresponds to $R=1$. The values indicated in the plots represent the median error rates (in \%). }
    \label{fig:single}
\end{figure}

Low numbers of labeled examples per class pose significant challenges that can only partly be addressed by a semi-SL approach.
One challenge is the high variance of label quality that comes with the random selection of labels.
This variation can strongly affect performance, as a good selection of labels may lead to much better results than the average. We shed more light on this effect for the natural limit of one label per class.
For this limit, \cref{fig:single} presents boxplots illustrating the distribution of classification error rates across different label seeds.
For the non-ensemble approach \diva{} (i.e., we use $R=1$), we indeed observe that many of the $100$ runs show substantially worse error rates than the median error (see \cref{fig:single}).
However, \divaens{} is much more robust to variations in label quality, with far fewer label sets resulting in substantially higher error rates.
One possible explanation for the remaining high error rates is that at least one label in these sets does not adequately represent its corresponding class (we show examples and elaborate in \cref{appendix:initial_labels}).
Such low quality labels are expected to result in high error rates for any approach.
The distributions shown in \cref{fig:single} suggest that the median error rate is an important additional evaluation metric when using few labels. Indeed, for any approach the median will be lower than the average. Notably, \divaens{} achieves for both CIFAR-10 and STL-10 a median error rate below \SI{1}{\%}.

\subsection{Comparison of Efficiency}

Beyond effectiveness, computational efficiency is another important aspect especially for large scale approaches.
\Cref{tab:results_runtime} compares the computational efficiency of \divaens{} and other approaches on ImageNet-1k using a total of \num{12811} training labels.
\begin{table}[htb]
    \caption{Comparison of GPU hours and error rate (in \%) on ImageNet-1k with \SI{1}{\%} labeled data. \diva{} corresponds to $R=1$.  Results for the benchmark methods are primarily taken from \cite{ZhaoEtAl2025} or the respective original publications.}
    \label{tab:results_runtime}
    \centering
    \resizebox{0.75\linewidth}{!}{
        \begin{tabular}{l l c r r@{$\,\pm\,$}l l }
            \toprule
            Algorithm &                   & Backbone  & GPU hours & \multicolumn{2}{c}{$12811$ $(1 \%)$} & Type                           \\
            \midrule
            CoMatch   & \cite{LiEtAl2021} & ResNet-50 & 248       & \multicolumn{2}{c}{$38.90$}          & NVIDIA GPU                     \\SimMatch&\cite{ZhengEtAl2022}&ResNet-50& 185&\multicolumn{2}{c}{$38.80$}& NVIDIA GPU\\PAWS&\cite{AssranEtAl2021}&ResNet-50& 525&\multicolumn{2}{c}{$36.20$}& NVIDIA V100 (16G)\\SimMatchV2&\cite{ZhengEtAl2023}&ResNet-50& 353&\multicolumn{2}{c}{$30.10$}& NVIDIA GPU\\DPT&\cite{YouEtAl2023}&ViT-H& 13550&\multicolumn{2}{c}{$19.80$}& NVIDIA V100 \\Semi-ViT&\cite{CaiEtAl2022}&ViT-H& 3680&\multicolumn{2}{c}{$20.00$}& NVIDIA V100 (32G)\\Super-SST&\cite{ZhaoEtAl2025}&ViT-S& 252&\multicolumn{2}{c}{$29.60$}& NVIDIA V100\\Semi-SST&\cite{ZhaoEtAl2025}&ViT-S& 687&\multicolumn{2}{c}{$28.60$}& NVIDIA V100\\
            \midrule
            \diva{}   &                   & ViT-H+/16 & 7         & $18.40$                              & $0.12$     & NVIDIA L40 (48GB) \\\divaens{}&&ViT-H+/16& 9&$\boldsymbol{18.02}$&$\boldsymbol{0.11}$& NVIDIA L40 (48GB)\\
            \bottomrule
        \end{tabular}
    }
\end{table}
It is important to note that exact runtimes are inherently dependent on implementation details and the hardware.
Nevertheless, relative performance trends can be expected to generalize across different settings.
Taking these considerations into account, the results show that the computational costs of \divaens{} tend to be particularly low.
The next-fastest competing method is SimMatch with approximately 185 GPU hours.
Note that the reported runtimes for our methods include only a single pass of the data through the DNN backbone to compute the DINOv3 embeddings, as we use frozen weights.
The substantial computational resources and GPU hours required to train DINOv3 \cite{SimeoniEtAl2026} are not included in these runtimes.
However, end-to-end semi-SL approaches may also rely on self-SL learning methods, e.g., DINOv2 and MAE weights are used for initialization in \cite[][]{ZhaoEtAl2025}.
A more detailed runtime breakdown for \divaens{} is provided in \cref{appendix:runtimes}.

\subsection{Ablation Study on Ensemble Size}
\begin{figure}[htb]
    \centering
    \includegraphics[width=0.9\linewidth]{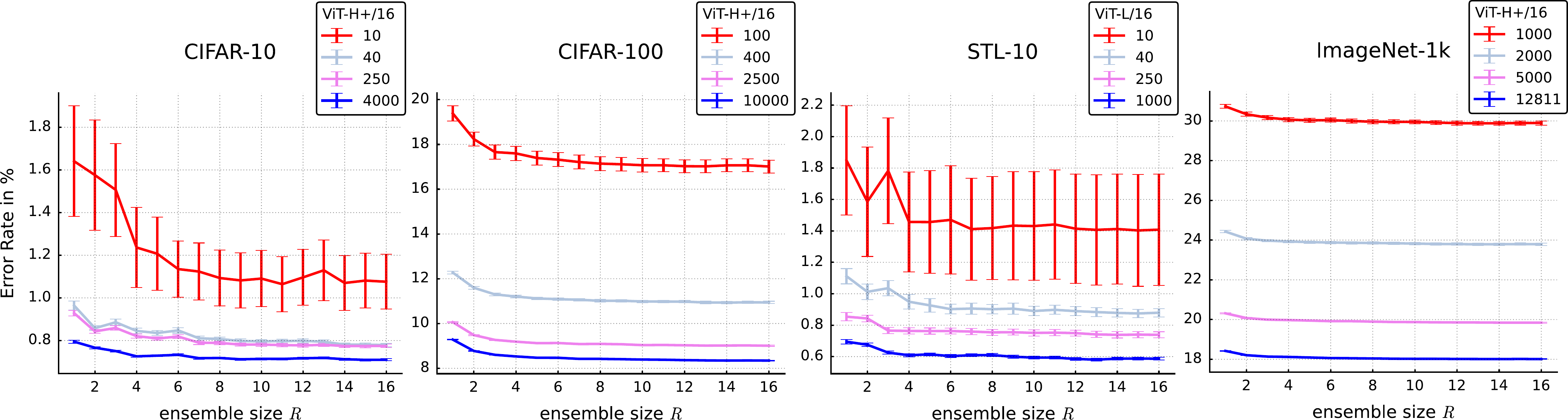}
    \caption{Error rates (in \%) of \divaens{} for varying ensemble sizes. Error rates are averaged over 50 different initial label sets, with error bars indicating the standard error of the mean. }
    \label{fig:ensemble}
\end{figure}

\Cref{fig:ensemble} shows the dependence of the error rate of \divaens{} on the ensemble size.
As can be observed, classification errors consistently decrease with increasing ensemble size. However, larger ensembles also result in higher computational costs.
As performance gains are most significant up to an ensemble size of approximately $R=8$, we used this size for all our experiments.
\vspace{-2em}
\FloatBarrier
\section{Conclusion}
We here introduced \divaens{}, which integrates self-supervised vision foundation models with graph-based semi-supervised learning (GSSL).
Concretely, \divaens{} uses an ensemble approach that leverages DINOv3 embeddings \cite{SimeoniEtAl2026,OquabEtAl2024} and variationally optimized GSSL models \cite{SalwigEtAl2026b}.
This integration makes \divaens{} efficiently applicable at very large scales (up to $\approx${}\,$840$\,M frozen DINOv3 parameters combined with up to $\approx${}\,$800$\,M parameters for GSSL ensembles).
The results in \cref{sec:results} further demonstrate the effectiveness of \divaens{}.
For the low-label regime of the visual object classification benchmarks CIFAR-10, CIFAR-100, STL-10, and ImageNet-1k, the here reported results substantially improve upon all previously reported error rates (see \cref{tab:results_cifar10_cifar100_stl10,tab:results_imagenet}).
Future work will benefit from further improvements in both self-SL and semi-SL, which will likely help to further close the gap between fully supervised classification and the natural limit of learning with only a single label per~class.
\vspace{-2em}

\section{Declaration of AI-Assisted Technologies Used}

We used LLMs to assist with the following tasks: editing author-produced text to improve language and grammar; identifying relevant literature in addition to the authors' own literature search; and writing or refining small portions of code for figure and table generation, as well as refactoring and documenting already implemented methods. All AI-assisted work was reviewed and validated by the authors. The LLMs used were from the GPT family (OpenAI), Elicit was used for literature research, and Gemini for enhanced general search. We did not use LLMs or AI tools for any other task. We take full responsibility for all submitted content.

\pagebreak
\appendix

\setcounter{figure}{0}
\setcounter{equation}{0}
\setcounter{table}{0}

\renewcommand*{\thefigure}{A\arabic{figure}}
\renewcommand*{\thetable}{A\arabic{table}}
\renewcommand*{\theequation}{A\arabic{equation}}

\section*{\Huge Appendix}

\section{Details on Learning and Inference}
\label[appendix]{appendix:learning_and_inference}

The v-MFA-GL algorithm \cite{SalwigEtAl2026b} is an integral component of the \divaens{} approach.
It is applied independently to each member of the ensemble.
Details of the concrete learning and inference equations on which v-MFA-GL is based can be found in the corresponding publications \cite{SalwigEtAl2025,SalwigEtAl2026b}.
For completeness and the reader's convenience, we reiterate the main methods and equations, and provide additional details on how they are applied for the here used ensemble approach.

\subsection{Details on Learning of MFA-based Data Densities}

The v-MFA-GL algorithm uses mixtures of factor analyzers (MFAs, \cite{Ghahramani1996,Richardson2018,SalwigEtAl2025}) as distribution models.
The MFA model is commonly defined using a categorical latent variable $c \in \{1, \dots, C\}$
and a continuous hidden variable $\bz \in \RR^{H}$. The latent $c$ indexes the mixture components,
and the latent $\bz$ contains the hidden factors. The generative model is then
defined by:
\begin{align}
    p(c\,|\,\bTheta)         = \pic, \quad
                             & p(\bz\,|\,\bTheta)       = \mathcal{N}(\bz; \boldsymbol{0}, \bIdentity), \nonumber \\
    p(\bx\,|\,\bz,c,\bTheta) & = \mathcal{N}(\bx; \bAc\bz+\bmuc, \bS)
    \label{eq:mfa},
\end{align}
where $\pi_c$ (with $\sum_c \pi_c = 1$) are the prior parameters,
$\bmuc$ are the means, $\bAc$ are the factor loading matrices and $\bS$ denotes a diagonal, shared covariance matrix.

For efficient training, the v-MFA-GL algorithm employs variational optimization techniques (compare \cref{sec:mfa-data-densities}).
Concretely, it uses a variational version of the expectation maximization (EM) algorithm (cf.\,\cite{HirschbergerEtAl2022,SalwigEtAl2025}).
The objective function to be maximized through variational optimization is the free energy, also known as the evidence lower bound (ELBO):
\begin{align}
    \FF(q; \bTheta) =     \sum\limits_{n,c}^{} q_{n}(c;\bTheta) \log p(c,\bxn\,|\,\bTheta) + \sum\limits_{n}^{}\HH\left[ q_n \right],
    \label{eq:FE}
\end{align}
where $q=(q_{1},\ldots,q_{N})$ are the variational distributions, and
$\mathcal{H}\left[ q_n \right] = - \mathbb{E}_{q_n}[\log \qnc ]$ denotes the Shannon entropy of $q_n$.
The here used variational EM approach (cf.\,\cite{HirschbergerEtAl2022,SalwigEtAl2025,SalwigEtAl2026b})
uses the family of truncated posteriors as variational distributions:
\begin{gather}
    \label{eq:truncated_posteriors}
    q_{n}(c;\bKK, \bTheta) = \frac{p(c\,|\,\bxn,\bTheta)}{\sum_{c'\in \KKn}p(c'\,|\,\bxn, \bTheta)} \delta(c\in \KKn),
\end{gather}
where $\delta(c\in\KKn)$ denotes the Iverson bracket, which is one if $c\in\KKn$ and zero otherwise. The sets  $\bKK = \mathcal{K}_{1:N}$ contain the mixture component indices for which the variational distribution $q_{n}(c;\bKK, \bTheta)$ is non-zero.
Each set is restricted to at most $C' \ll C$ components for each data point.
The variational approach optimizes the truncated posteriors (\cref{eq:truncated_posteriors}) to focus on the most relevant components $c$ (while components with smaller posterior mass are set to zero).
Additionally, the use of partial E-steps restricts the required evaluations of joint probabilities to subsets of size $S\ll{}C$, where $S$ denotes the maximum subset size (see \cite{SalwigEtAl2025} for details).
The computational complexity of a single MFA optimization step is consequently reduced from $\mathcal{O}(NCDH)$ to $\mathcal{O}(NSDH)$.
Across the full optimization process, this reduction results in a runtime that scales sublinearly with $NC$ (see \cite{SalwigEtAl2025}).

\subsection{Details on Component-to-Label Assignments}
After the MFA density model has been successfully optimized, the next step of the v-MFA-GL algorithm is to infer the relationship between each mixture component and the label classes
(see \cite{SalwigEtAl2026b}).
To this end, a graph $\bW$ is first constructed to capture the relationships between the mixture components.
This graph is constructed via
\begin{align}
    \label{eq:weight_matrix}
    \bW = \bZ^T \bZ,
\end{align}
with diagonal elements set to zero.
Here, $\bZ$ is the data-to-component assignment matrix given in \cref{eq:annealed_joints}.
To infer then the relationship between each mixture component and the label classes, the following cost function is minimized w.r.t.\ the component-to-label assignment matrix $\bAl$ (compare Eq.\,(6) in \cite{SalwigEtAl2026b})
\begin{align}
    Q(\bAl) = & \left\lVert \bZ_{l} \bAl - \bY_{l}\right\rVert^2_F + \gamma \tr\left(\bAl^T\bL\bAl\right). \label{eq:framework}
\end{align}
Here, $\bY_l $ denotes the binary class indicator matrix of the labeled data points, with an entry of 1 if a labeled data point $\bxn$ belongs to class $k$, and 0 otherwise. $\bZ_l $ is the corresponding data-to-component matrix for labeled data. $\gamma>0$ controls the trade-off between label fitting and smoothness (see \cref{sec:component_to_label_assignments}) and $\bL$ denotes the normalized Laplacian matrix, given by
\begin{align}
    \label{eq:laplacian}
    \bL = \bIdentity - \bD^{-\frac{1}{2}} \bW \bD^{-\frac{1}{2}}\,,
\end{align}
where $\bIdentity$ is the identity matrix and $\bD$ is a diagonal matrix with $D_{cc} = \sum_{\ct} W_{c\ct}$.
To obtain the optimal component-to-label assignment matrix $\bAl$, the resulting linear system
\begin{align}
    \label{eq:linear_system}
    \left( \bZ_l^T \bZ_l + \gamma \bL \right) \bAl = \bZ_l^T \bY
\end{align}
is solved using the conjugate gradient (CG) method \cite{Shewchuk1994}.

The use of truncated posteriors (\cref{eq:truncated_posteriors}) naturally integrates density and graph learning. The focus on relevant posterior mass reduces computational complexity for density learning, and provides sparse graphs for efficient and effective computations of the component-to-label assignment matrix $\bAl$.

In the \divaens{} approach, we exploit the fast and effective learning of both MFA densities and component-to-label assignment matrices $\bAl$.
Unlike the v-MFA-GL approach \cite{SalwigEtAl2026b}, which did not consider an ensemble formulation, \divaens{} combines a collection of $R$ component-to-label assignment matrices $\bAl^{({r})}$, which can be reused together with the ensemble of learned data densities (with parameters $\bTheta^{(r)}$) for inference on unseen data.

\section{Details on Numerical Experiments}

Below, we provide additional details on the numerical experiments. This includes supplementary information on the datasets in \cref{appendix:datasets} and preprocessing in \cref{appendix:preprocessing}, along with further details regarding the implementations and hyperparameters of \divaens{} in \cref{appendix:algorithms}  and the hardware used in \cref{appendix:hardware}.
\subsection{Datasets}
\label[appendix]{appendix:datasets}

\noindent In the following, we briefly describe the datasets used in our numerical experiments.
The main properties of the datasets are summarized in \cref{tab:datasets}.

\begin{table}[htb]
    \centering
    \caption{Description of the used datasets. For ImageNet-1k, we use the official validation split as test set.}
    \label{tab:datasets}
    \resizebox{0.6\linewidth}{!}{
        \begin{tabular}{llrrcr}
            \toprule
            \multicolumn{2}{c}{Dataset} & \multicolumn{1}{c}{$N_{\mathrm{train}}$} & \multicolumn{1}{c}{$N_{\mathrm{test}}$} & \multicolumn{1}{c}{$\mathcal{W} \times \mathcal{H} \times \mathcal{C}$} & \multicolumn{1}{c}{$K$}          \\
            \midrule
            CIFAR-10                    & \cite{CIFAR10}                           & 50$\,$000                               & 10$\,$000                                                               & 32 $\times$ 32 $\times$ 3 & 10   \\
            CIFAR-100                   & \cite{CIFAR10}                           & 50$\,$000                               & 10$\,$000                                                               & 32 $\times$ 32 $\times$ 3 & 100  \\
            STL-10                      & \cite{STL10}                             & 100$\,$000                              & 8$\,$000                                                                & 96 $\times$ 96 $\times$ 3 & 10   \\
            ImageNet-1k                 & \cite{IMAGENET}                          & 1$\,$281$\,$167                         & 50$\,$000                                                               & variable                  & 1000 \\
            \bottomrule
        \end{tabular}
    }
\end{table}

\myparagraph{CIFAR-10}
The CIFAR-10 dataset \cite{CIFAR10} consists of \num{50 000} training and \num{10 000} test natural color images, with a resolution of $32 \times 32$ pixels. The dataset is divided into 10 classes: airplane, automobile, bird, cat, deer, dog, frog, horse, ship, and truck.

\myparagraph{CIFAR-100}
The CIFAR-100 dataset \cite{CIFAR10} also consists of \num{50 000} training and \num{10 000} test natural color images, with a resolution of $32 \times 32$ pixels. The dataset is divided into 100 classes ("fine" labels), which are grouped into 20 superclasses ("coarse" labels). We use here the 100 classes ("fine" labels) as the target labels.

\myparagraph{STL-10}
The STL-10 dataset \cite{STL10} consists of \num{5 000} labeled and \num{100 000} unlabeled training images, as well as \num{10 000} test images, with a resolution of $96 \times 96$ pixels.
The dataset is divided into 10 classes: airplane, bird, car, cat, deer, dog, horse, monkey, ship, and truck.

The authors of \cite{YannEtAl2025} found that the STL-10 dataset contains several duplicate data points and provided a deduplicated version, referred to as CleanSTL-10. They removed \num{7 545} samples from the training set that were identified as duplicates of samples in the test set. Consequently, \num{5 000} labeled and \num{92 455} unlabeled training samples remained. We use this version of the STL-10 dataset in our experiments.

\myparagraph{ImageNet-1k}
The ImageNet-1k dataset \cite{IMAGENET} consists of \num{1 281 167} training, \num{50 000} validation, and \num{100 000} test natural color images with varying resolutions. As the labels for the test set are not publicly available, we use the validation split as the test split, as is common in the literature. The dataset is divided into \num{1 000} classes.

\subsection{Preprocessing}
\label[appendix]{appendix:preprocessing}

To preprocess the images for input into DINOv2 and DINOv3, we followed the preprocessing protocols specified in their respective repositories \cite{DINOv2,DINOv3}.

For DINOv2, the preprocessing pipeline consisted of four sequential operations. First, images were resized to a size of 256 pixels using bicubic interpolation. Subsequently, a center crop of $224 \times 224$ pixels was applied and pixel values were scaled to the range $[0, 1]$. The resulting images were then normalized using the standard ImageNet channel-wise mean and standard deviation values.

For DINOv3, images were resized to a fixed resolution of $256 \times 256$ pixels using antialiasing. Subsequently, pixel values were scaled to the range $[0, 1]$. Finally, channel-wise normalization was performed using the standard ImageNet channel-wise mean and standard deviation values.

Following feature extraction with DINOv2 and DINOv3, the resulting image embeddings were $L_2$-normalized and subsequently scaled by a factor of 100 to improve numerical stability during density learning.

\subsection{Details on Implementations and Hyperparameters}
\label[appendix]{appendix:algorithms}

In the following, we describe the implementation of \divaens{} and the Linear Probe algorithm, which serves as a baseline in the control experiment presented in \cref{appendix:other_methods}. The main hyperparameters of \divaens{} are summarized in \cref{tab:hyperparameters}.

\begin{table}[htb]
    \centering
    \caption{Hyperparameters of \divaens{}.}
    \label{tab:hyperparameters}
    \renewcommand{\arraystretch}{1.15}
    \resizebox{0.6\linewidth}{!}{
        \begin{tabular}{ccccc}
            \toprule
            Hyperparameter        & CIFAR-10 & CIFAR-100 & STL-10 & ImageNet-1k \\
            \midrule
            \#components $C$      & 1000     & 1000      & 1000   & 10000       \\
            $\KKn$ set size $C'$  & 3        & 3         & 3      & 10          \\
            hyperplane dim. $H$   & 5        & 5         & 5      & 5           \\
            ensemble size $R$     & 8        & 8         & 8      & 8           \\
            inverse temp. $\beta$ & $1/D$    & $1/D$     & $1/D$  & $1/D$       \\
            \bottomrule
        \end{tabular}
    }
\end{table}

\myparagraph{\divaens{}}
The \divaens{} algorithm is developed as part of this work and builds upon DINOv2 \cite{DINOv2}, DINOv3 \cite{DINOv3}, and the v-MFA-GL algorithm \cite{GSSL}.
Its implementation relies on the official implementations of these three methods.
While DINOv2 and DINOv3 remain unmodified, the v-MFA-GL algorithm is extended in this work to incorporate the ensemble approach and support inductive inference.
The \divaens{} source code is available on GitHub.\footnote{\url{https://github.com/salwig/diva}}

Unless stated otherwise, the hyperparameters used in the \divaens{} experiments are summarized in \cref{tab:hyperparameters}.
All remaining hyperparameters associated with DINOv2, DINOv3, and v-MFA-GL are kept at their respective default values.

\myparagraph{Linear Probe}
To train a linear classifier on top of frozen DINO features, we initialized the classifier weights with Gaussian noise with zero mean and standard deviation $\sigma = 0.01$ and initialized the bias to zero.
We optimized cross-entropy loss of all labeled data points for 200 epochs using Adam, with a batch size of 1024 and an initial learning rate of $10^{-3}$.
We used the \texttt{ReduceLROnPlateau} learning-rate scheduler with a \texttt{factor} of 0.5 and \texttt{patience} of 16, i.e., the learning rate was halved when the cross-entropy loss did not improve for 16 epochs.

\subsection{Hardware}
\label[appendix]{appendix:hardware}

All experiments were conducted on NVIDIA L40 (48GB) GPUs and AMD Genoa EPYC 9554 CPUs.
The components of \divaens{} involving DINOv2 or DINOv3 were executed on the GPUs, while the learning of the v-MFA-GL ensembles was performed on the CPUs.

\section{Additional Results}

In this section, we provide additional results to \cref{sec:results} in the main text.
This includes results for larger numbers of labeled examples on CIFAR-10, CIFAR-100, and STL-10, as well as Top-5 error rates on ImageNet-1k in \cref{appendix:top5}.
Furthermore, we provide an analysis of the varying error rates when using a single label per class in \cref{appendix:initial_labels} and a detailed breakdown of the runtime in \cref{appendix:runtimes}.

\subsection{Additional Comparisons with SOTA Methods}
\label[appendix]{appendix:top5}

\myparagraph{Large Label Sets}
In \cref{sec:quality}, we compared \divaens{} against several state-of-the-art semi-SL methods using only one or a few labels per class.
This setting represents the primary focus of our work.
However, existing benchmarks in the literature also consider settings with substantially more labeled data, such as 400 labels per class for CIFAR-10 and 100 labels per class for CIFAR-100 and STL-10.
For completeness, we also report the results of \divaens{} for these settings and compare it against the same methods as in \cref{tab:results_cifar10_cifar100_stl10}.
The results are presented in \cref{tab:error_rates_large}.
Unlike \cref{tab:results_cifar10_cifar100_stl10}, \cref{tab:error_rates_large} does not include results for FixMatch+Sel+Reg \cite{KimEtAl2022}, Less \cite{LucasEtAl2022}, or SelfSAGCN \cite{YangEtAl2021}, as, to the authors' knowledge, no results are available for these methods under the considered label sizes.

\begin{table}[htb]
    \caption{Error rates (in \%) of the benchmark methods and our proposed method using 400 labels per class on CIFAR-10 and 100 labels per class on CIFAR-100 and STL-10. \diva{} corresponds to $R=1$.  Results for the benchmark methods are primarily taken from \cite{ZhaoEtAl2025,YannEtAl2025}, or the respective original publications.}
    \label{tab:error_rates_large}
    \centering
    \resizebox{0.7\linewidth}{!}{
        \begin{tabular}{l l R{3.6em}@{$\,\pm\,$}L{3.6em} R{3.6em}@{$\,\pm\,$}L{3.6em}  R{3.6em}@{$\,\pm\,$}L{3.6em} }
            \toprule
            \multirow{3}{*}{Algorithm} &                      & \multicolumn{2}{c}{CIFAR-10}               & \multicolumn{2}{c}{CIFAR-100}              & \multicolumn{2}{c}{STL-10}                                             \\
            \cmidrule(lr){3-4} \cmidrule(lr){5-6} \cmidrule(lr){7-8}
                                       &                      & \multicolumn{2}{c}{$4000$}                 & \multicolumn{2}{c}{$10000$}                & \multicolumn{2}{c}{$1000$}                                             \\
            \cmidrule(lr){3-4} \cmidrule(lr){5-6} \cmidrule(lr){7-8}
                                       &                      & \multicolumn{2}{c}{$400$ labels per class} & \multicolumn{2}{c}{$100$ labels per class} & \multicolumn{2}{c}{$100$ labels per class}                             \\
            \midrule
            $\pi$-model                & \cite{LaineEtAl2017} & $13.63$                                    & $0.07$                                     & $36.73$                                    & $0.05$ & $31.34$ & $0.64$ \\Pseudo-Labeling&\cite{LeeEtAl2013}&$15.32$&$0.35$&$36.58$&$0.12$&$30.77$&$0.04$\\MeanTeacher&\cite{TarvainenEtAl2017}&$8.29$&$0.10$&$31.39$&$0.11$&$27.92$&$1.65$\\VAT&\cite{MiyatoEtAl2019}&$10.90$&$0.16$&$32.14$&$0.31$&$40.98$&$0.96$\\MixMatch&\cite{BerthelotEtAl2019}&$6.55$&$0.05$&$27.74$&$0.27$&$20.17$&$0.67$\\ReMixMatch&\cite{BerthelotEtAl2020}&$4.65$&$0.09$&$20.04$&$0.13$&$6.44$&$0.15$\\UDA&\cite{XieEtAl2020}&$4.36$&$0.09$&$23.12$&$0.45$&$6.23$&$0.28$\\FixMatch&\cite{SohnEtAl2020}&$4.26$&$0.01$&$22.06$&$0.10$&$5.82$&$0.06$\\Dash&\cite{XuEtAl2021}&$4.36$&$0.10$&$21.88$&$0.07$&$6.30$&$0.49$\\MPL&\cite{PhamEtAl2021}&$4.55$&$0.04$&$21.74$&$0.09$&$6.66$&$0.01$\\CoMatch&\cite{LiEtAl2021}&$4.27$&$0.12$&$22.11$&$0.22$&$5.71$&$0.08$\\CRMatch&\cite{FanEtAl2023}&$3.65$&$0.04$&$19.89$&$0.23$&$6.53$&$0.36$\\FlexMatch&\cite{ZhangEtAl2021}&$4.19$&$0.01$&$21.75$&$0.15$&$6.08$&$0.34$\\SCMatch&\cite{GuiEtAl2022}&$4.22$&$0.08$&\multicolumn{2}{c}{--}&\multicolumn{2}{c}{--}\\AdaMatch&\cite{BerthelotEtAl2022}&$4.36$&$0.05$&$21.99$&$0.15$&$6.01$&$0.02$\\SimMatch&\cite{ZhengEtAl2022}&$4.41$&$0.07$&$21.50$&$0.11$&$5.74$&$0.31$\\SimMatchV2&\cite{ZhengEtAl2023}&$4.33$&$0.16$&$21.37$&$0.20$&$5.65$&$0.26$\\FreeMatch&\cite{WangEtAl2023a}&$4.16$&$0.06$&$21.81$&$0.17$&$5.81$&$0.32$\\SoftMatch&\cite{ChenEtAl2023}&$4.27$&$0.05$&$21.86$&$0.16$&$5.79$&$0.15$\\SequenceMatch&\cite{NguyenEtAl2024a}&$4.15$&$0.01$&$20.10$&$0.04$&$5.56$&$0.35$\\EPASS&\cite{NguyenEtAl2024b}&$4.23$&$0.05$&$21.32$&$0.14$&$5.40$&$0.12$\\Super-SST&\cite{ZhaoEtAl2025}&$1.61$&$0.18$&$14.20$&$0.17$&$1.45$&$0.10$\\Semi-SST&\cite{ZhaoEtAl2025}&$1.41$&$0.10$&$13.50$&$0.14$&$1.36$&$0.08$\\APIMatch&\cite{WangEtAl2026}&$3.93$&$0.09$&$21.36$&$0.17$&$5.61$&$0.17$\\BidMatch&\cite{YangEtAl2026}&\multicolumn{2}{c}{--}&$21.24$&$0.10$&$5.26$&$0.11$\\SemiOccam&\cite{YannEtAl2025}&$3.45$&$0.16$&$21.21$&$0.26$&$4.15$&$0.07$\\
            \midrule
            \diva{} (ViT-L)            &                      & $1.25$                                     & $0.07$                                     & $11.25$                                    & $0.20$ & $0.71$  & $0.10$ \\\diva{} (ViT-H+)&&$0.79$&$0.05$&$9.28$&$0.15$&$1.46$&$0.23$\\\divaens{} (ViT-L)&&$1.11$&$0.04$&$9.80$&$0.13$&$\boldsymbol{0.59}$&$\boldsymbol{0.07}$\\\divaens{} (ViT-H+)&&$\boldsymbol{0.71}$&$\boldsymbol{0.03}$&$\boldsymbol{8.45}$&$\boldsymbol{0.12}$&$0.96$&$0.14$\\
            \bottomrule
        \end{tabular}
    }
\end{table}

The results in \cref{tab:error_rates_large} show that \divaens{} achieves state-of-the-art performance even with substantially more labeled data, as considered in \cref{tab:results_cifar10_cifar100_stl10}, consistently outperforming competing methods.
Similar to the results obtained with fewer labels, \divaens{} achieves error rates less than half those of the previous state-of-the-art methods on CIFAR-10 and CIFAR-100.
On STL-10, \divaens{} with a ViT-L/16 backbone again substantially outperforms previous methods, while the ViT-H+/16 variant remains competitive but yields higher error rates.

\myparagraph{Top-5 Error on ImageNet-1k}
In addition to the Top-1 error rate, which measures the proportion of samples for which \emph{the} highest-ranked prediction does not match the ground-truth class, the Top-5 error rate is another established benchmark metric. The Top-5 error rate measures the proportion of samples for which the ground-truth class is not among the \emph{five} highest-ranked predictions.
In \cref{tab:error_rates_top5}, we compare \divaens{} against the semi-SL methods from \cref{tab:results_imagenet} for which Top-5 error rates are also reported on ImageNet-1k, using $5000$, $12811$, and $128116$ labeled data points.
\begin{table}[htb]
    \caption{Top-5 error rates (in \%) of the benchmark methods and our proposed methods on ImageNet-1k for varying numbers of labeled data points. \diva{} corresponds to $R=1$. Results for the benchmark methods are primarily taken from \cite{NguyenEtAl2024a}, or their respective original publications.}
    \label{tab:error_rates_top5}
    \centering
    \resizebox{0.7\linewidth}{!}{
        \begin{tabular}{l l c  R{3.2em}@{$\,\pm\,$}L{3.2em} R{3.2em}@{$\,\pm\,$}L{3.2em} R{3.2em}@{$\,\pm\,$}L{3.2em} }
            \toprule
            \multirow{3}{*}{Algorithm} &                    & \multirow{3}{*}{Backbone} & \multicolumn{6}{c}{ImageNet-1k}                                                                                                                                          \\
            \cmidrule(lr){4-9}
                                       &                    &                           & \multicolumn{2}{c}{$5000$}                   & \multicolumn{2}{c}{$12811$ $(1\%)$}           & \multicolumn{2}{c}{$128116$ $(10\%)$}                                     \\
            \cmidrule(lr){4-5} \cmidrule(lr){6-7} \cmidrule(lr){8-9}
                                       &                    &                           & \multicolumn{2}{c}{$\approx 5$ labels/class} & \multicolumn{2}{c}{$\approx 13$ labels/class} & \multicolumn{2}{c}{$\approx 128$ labels/class}                            \\
            \midrule
            UDA                        & \cite{XieEtAl2020} & ResNet-50                 & \multicolumn{2}{c}{--}                       & \multicolumn{2}{c}{--}                        & \multicolumn{2}{c}{$11.20$}                                               \\MPL&\cite{PhamEtAl2021}&ResNet-50&\multicolumn{2}{c}{--}&\multicolumn{2}{c}{--}&\multicolumn{2}{c}{$8.62$}\\FixMatch&\cite{SohnEtAl2020}&ResNet-50&\multicolumn{2}{c}{--}&\multicolumn{2}{c}{--}&\multicolumn{2}{c}{$10.90$}\\CoMatch&\cite{LiEtAl2021}&ResNet-50&\multicolumn{2}{c}{--}&\multicolumn{2}{c}{$13.60$}&\multicolumn{2}{c}{$8.60$}\\SimMatch&\cite{ZhengEtAl2022}&ResNet-50&\multicolumn{2}{c}{--}&\multicolumn{2}{c}{$12.90$}&\multicolumn{2}{c}{$8.40$}\\SimMatchV2&\cite{ZhengEtAl2023}&ResNet-50&\multicolumn{2}{c}{--}&\multicolumn{2}{c}{$10.00$}&\multicolumn{2}{c}{$7.80$}\\SimCLRv2&\cite{ChenEtAl2020}&ResNet-152&\multicolumn{2}{c}{--}&\multicolumn{2}{c}{$6.60$}&\multicolumn{2}{c}{$4.50$}\\SequenceMatch&\cite{NguyenEtAl2024a}&ResNet-50&\multicolumn{2}{c}{--}&\multicolumn{2}{c}{--}&\multicolumn{2}{c}{$8.10$}\\EPASS&\cite{NguyenEtAl2024b}&ResNet-50&\multicolumn{2}{c}{--}&\multicolumn{2}{c}{$12.41$}&\multicolumn{2}{c}{$7.44$}\\Semi-ViT&\cite{CaiEtAl2022}&ViT-H&\multicolumn{2}{c}{--}&\multicolumn{2}{c}{$6.90$}&\multicolumn{2}{c}{$\boldsymbol{3.40}$}\\
            \midrule
            \diva{}                    &                    & ViT-H+/16                 & $5.75$                                       & $0.11$                                        & $5.04$                                         & $0.08$ & $4.11$ & $0.05$ \\\divaens{}&&ViT-H+/16&$\boldsymbol{5.25}$&$\boldsymbol{0.09}$&$\boldsymbol{4.58}$&$\boldsymbol{0.07}$&$3.62$&$0.04$\\
            \bottomrule
        \end{tabular}
    }
\end{table}

As shown in \cref{tab:error_rates_top5}, \divaens{} remains highly competitive and achieves state-of-the-art performance with \num{12811} labeled examples. Notably, even with only \num{5000} labeled examples, \divaens{} achieves a lower Top-5 error rate than all competing methods using \num{12811} labeled examples.

\subsection{Initial Labels}
\label[appendix]{appendix:initial_labels}

\begin{figure*}[htbp]
    \centering
    \includegraphics[width=0.84\linewidth]{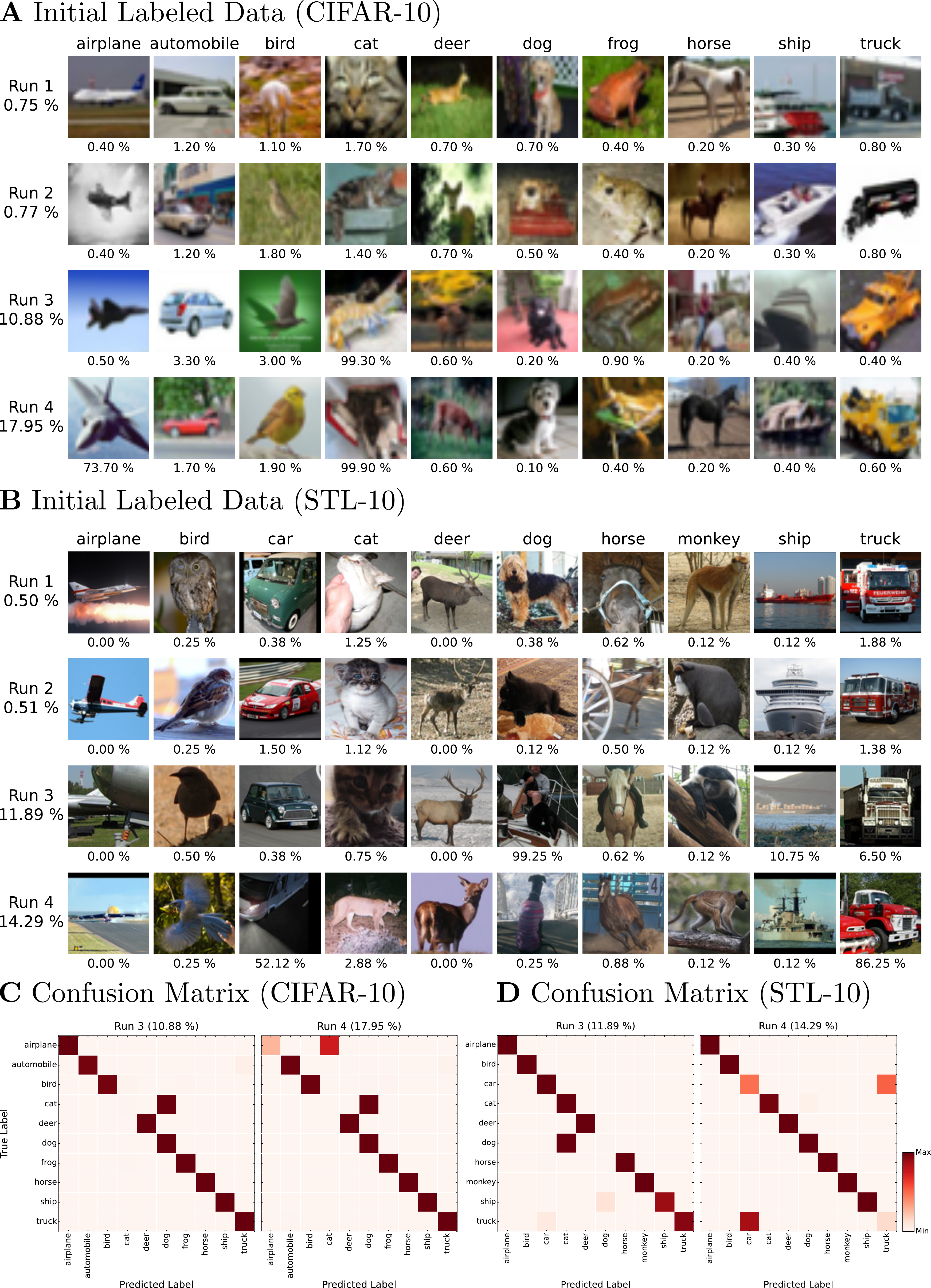}
    \caption{(\textbf{A}) and (\textbf{B}): Initial labeled examples for CIFAR-10 and STL-10, with exactly one labeled example per class. (\textbf{C}) and (\textbf{D}): corresponding confusion matrices. The colorbar applies to all confusion matrix plots.}
    \label{fig:initial-labels}
\end{figure*}

In \cref{fig:single}, we observed that \divaens{} improves robustness to variations in label quality compared to \diva{}.
Nevertheless, a small number of runs still exhibit notably higher error rates on CIFAR-10 and STL-10.
In the following, we take a closer look at the labeled data points that were used in these particular runs.
\Cref{fig:initial-labels} (A) and (B) show the sets of labeled data points used in four different runs of \divaens{} on the CIFAR-10 and STL-10 benchmarks, respectively.
As we used only one label per class, only the ten images shown were used as labeled examples in each run, while all remaining training images were unlabeled.
The top two rows (runs $1$ and $2$) show the initial label sets that resulted in the two lowest test error rates, while the bottom two rows (runs $3$ and $4$) show those that resulted in the two highest test error rates across our experiments in \cref{sec:results}.
The overall test error rate is indicated on the left, while the number below each image represents the error rate for the corresponding class.
Additionally, \cref{fig:initial-labels} includes the confusion matrices for runs $3$ and $4$ on CIFAR-10 (C) and STL-10 (D), respectively. The confusion matrices for runs $1$ and $2$ on both datasets are dominated by the main diagonal and therefore omitted.

The results indicate that the relatively high overall error rates in the respective runs (runs $3$ and $4$ on CIFAR-10 and STL-10) can be attributed to one or two labeled training images that are presumably not representative of their respective classes.
Consequently, the error rates are particularly high for one or two classes, while remaining comparatively low for the others.
For instance, in run 3 on CIFAR-10, \divaens{} classifies the majority of cat images as dogs (see \cref{fig:initial-labels}, C), resulting in an error rate of nearly 100 \% for the cat class, while the error rates for the remaining classes are considerably lower (below 4 \%).
A similar pattern is observed in run 4, where airplanes are additionally misclassified as cats, presumably due to a poor example for a cat image. This results in substantially increased error rates for both the cat and airplane classes (see \cref{fig:initial-labels}, C).

Run 3 on STL-10 provides a particularly notable example, as the initial sample selected for the dog class not only depicts a dog but also contains a ship in the background (see \cref{fig:initial-labels}, B).
In this run, \divaens{} misclassifies almost all dog images as cats, resulting in an error rate of almost $100\%$ for the dog class (see \cref{fig:initial-labels}, D).
Additionally, a small number of ship images were misclassified as dogs.
In run 4, \divaens{} struggles to distinguish between cars and trucks.
Notably, the labeled image used for the car class in this case depicts a motorhome.
This randomly selected car image is presumably less representative of the car class, which may explain the increased confusion with trucks (see \cref{fig:initial-labels}, D).

The direct inspection of the labeled images suggests that poor label quality is likely the main cause of the remaining classification errors of \divaens{} for CIFAR-10 and STL-10.
For these standard benchmarks, the \divaens{} approach may thus be very close to the optimal error rate achievable with a single label per class.

\subsection{Runtimes}
\begin{figure}[htb]
    \centering
    \includegraphics[width=0.98\linewidth]{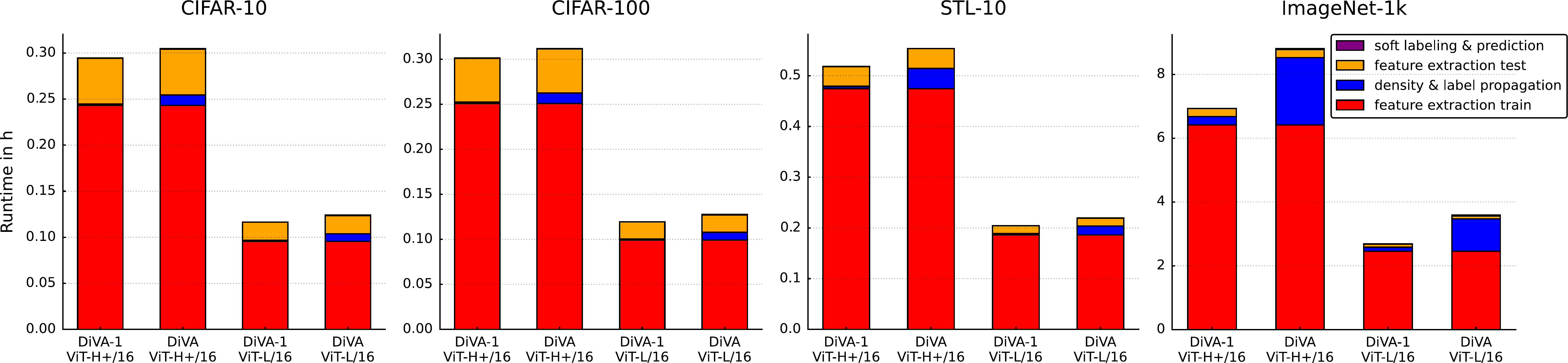}
    \caption{Breakdown of the runtime into different steps. The legend on the right holds for all subplots.}
    \label{fig:runtimes}
\end{figure}

\label[appendix]{appendix:runtimes}
In addition to the overall runtimes reported in \cref{tab:results_runtime}, we take a closer look at the computational costs of the individual components of \divaens{}.
The training procedure of \divaens{} comprises feature extraction using the DINOv3 model and the training of a GSSL ensemble, which involves learning an MFA-based data density model and a component-to-label matrix $\bAl^{(r)}$ for each ensemble member.
During inference, the test data are first embedded using DINOv3. Subsequently, soft labels are computed for each ensemble member and finally aggregated to obtain the predicted labels for the test data.
\Cref{fig:runtimes} breaks down the total runtime into these components.
The time required to extract features from the input data using DINOv3 is denoted as ``feature extraction train'' for the train data and ``feature extraction test'' for the test data, respectively.
The time for fitting the density model to the embedded training data, and learning  a component-to-label assignment matrix $\bAl^{(r)}$ for each ensemble member is denoted as ``density \& label propagation''.
Finally, ``soft labeling \& prediction'' denotes the time required to produce the soft labels for each ensemble member, aggregating them and estimate the final inductive predictions for the test data.

As shown in \cref{fig:runtimes}, feature extraction from the training set accounts for the largest share of the overall runtime.
Using DINOv3 ViT-H+/16 instead of DINOv3 ViT-L/16 increases the feature extraction time by approximately a factor of $2.5$.
The second-largest runtime component depends on the dataset and is either feature extraction from the test set or the training of the GSSL ensemble.
While training an ensemble of $8$ models requires approximately eight times as long as training a single model, its overall contribution to the runtime remains small compared to feature extraction. Finally, prediction takes only a negligible amount of time compared to the other components and is therefore barely visible in \cref{fig:runtimes}.

\section{Control Experiments}
\label[appendix]{appendix:control_experiments}

In this section, we provide control experiments complementing the results from the main text.
This includes a comparison of \divaens{} to methods that use the same DINO embeddings in \cref{appendix:other_methods}, and a detailed analysis of the performance of \divaens{} with different backbones and DINO models in \cref{appendix:alternative_backbones}.

\subsection{Comparison to Methods using DINO Embeddings}
\label[appendix]{appendix:other_methods}

Our proposed method combines high-quality embeddings extracted by the self-supervised DINOv3 model with an ensemble of GSSL models based on v-MFA-GL to model the label information within the resulting embedding space.
Both components play a crucial role in the classification performance of \divaens{}.

To investigate the contributions of both components to the classification performance, we compare \divaens{} with other methods that also build upon DINO embeddings.
Specifically, we consider SemiOccam \cite{YannEtAl2025}, which applies Gaussian mixture models to DINO embeddings, as well as two approaches \cite{RothenbergerEtAl2023} that train a linear classifier (LinearProbe) and multilayer perceptron (MLP) on top of DINO-based embeddings.
In addition, we implemented our own linear classifier, denoted as ``LinearProbe (ours)'', which is trained exclusively on the labeled examples.
Consequently, this linear classifier reflects the performance achievable using only DINO feature representations and available labeled data, without additional semi-SL techniques.
Similar to the experimental setup described in \cref{sec:results}, we evaluate this classifier over $50$ independent runs for each dataset and label set size, using a different random selection of labeled examples in each run.

To ensure a fair comparison and control for the influence of the feature extractor, we use the same DINO models and underlying backbones across all methods.
These include DINOv2 with ViT-L/14 backbone and DINOv3 with ViT-L/16 and ViT-H+/16 backbones.

The results are presented in Tabs.~\ref{tab:backbone_comparison_cifar10}, \ref{tab:backbone_comparison_cifar100}, \ref{tab:backbone_comparison_stl10} and \ref{tab:backbone_comparison_imagenet}
for CIFAR-10, CIFAR-100, STL-10, and ImageNet-1k, respectively.
The results for SemiOccam, LinearProbe and MLP  are identical to those reported in \cref{tab:results_cifar10_cifar100_stl10,tab:results_imagenet}. The same applies to \divaens{} and \diva{} using DINOv3 with ViT-L/16 and ViT-H+/16 backbones.
These results are repeated here for completeness.
\begin{table}[tbp]
    \caption{Comparison of methods using the same DINO features on CIFAR-10. Error rates (in \%) are reported as mean $\pm$ standard deviation. The best error rates within the same version of DINO and value of $N_l$ are highlighted in bold.}
    \label{tab:backbone_comparison_cifar10}
    \centering
    \resizebox{0.7\linewidth}{!}{
        \begin{tabular}{ l l  r@{$\,\pm\,$}l r@{$\,\pm\,$}l r@{$\,\pm\,$}l r@{$\,\pm\,$}l r@{$\,\pm\,$}l }
            \toprule
            \multirow{3}{*}{Algorithm} &                     & \multicolumn{10}{c}{CIFAR-10}                                                                                                                                                                                                                                                                                    \\
            \cmidrule(lr){3-12}
                                       &                     & \multicolumn{2}{c}{$10$}            & \multicolumn{2}{c}{$20$}             & \multicolumn{2}{c}{$40$}             & \multicolumn{2}{c}{$250$}             & \multicolumn{2}{c}{$4000$}                                                                                                                           \\
            \cmidrule(lr){3-4} \cmidrule(lr){5-6} \cmidrule(lr){7-8} \cmidrule(lr){9-10} \cmidrule(lr){11-12}
                                       &                     & \multicolumn{2}{c}{$1$ label/class} & \multicolumn{2}{c}{$2$ labels/class} & \multicolumn{2}{c}{$4$ labels/class} & \multicolumn{2}{c}{$25$ labels/class} & \multicolumn{2}{c}{$400$ labels/class}                                                                                                               \\
            \midrule
            \multicolumn{12}{c}{DINOv2 ViT-L/14}                                                                                                                                                                                                                                                                                                                                \\
            \myhdashline
            SemiOccam                  & \cite{YannEtAl2025} & \multicolumn{2}{c}{--}              & \multicolumn{2}{c}{--}               & $3.51$                               & $0.12$                                & $3.47$                                 & $0.17$              & $3.45$              & $0.16$                                                          \\
            LinearProbe (our)          &                     & $38.02$                             & $4.46$                               & $21.94$                              & $2.89$                                & $12.92$                                & $2.22$              & $2.69$              & $0.33$              & $0.96$              & $0.07$              \\
            \diva{}                    &                     & $1.52$                              & $2.21$                               & $0.98$                               & $0.27$                                & $0.92$                                 & $0.08$              & $0.92$              & $0.08$              & $0.86$              & $0.05$              \\
            \divaens{}                 &                     & $\boldsymbol{1.24}$                 & $\boldsymbol{1.95}$                  & $\boldsymbol{0.81}$                  & $\boldsymbol{0.12}$                   & $\boldsymbol{0.78}$                    & $\boldsymbol{0.06}$ & $\boldsymbol{0.78}$ & $\boldsymbol{0.05}$ & $\boldsymbol{0.74}$ & $\boldsymbol{0.03}$ \\
            \myhdashline
            \multicolumn{12}{c}{DINOv3 ViT-L/16}                                                                                                                                                                                                                                                                                                                                \\
            \myhdashline
            LinearProbe (our)          &                     & $35.77$                             & $4.57$                               & $21.18$                              & $3.04$                                & $11.82$                                & $2.37$              & $2.69$              & $0.23$              & $\boldsymbol{1.11}$ & $\boldsymbol{0.06}$ \\
            \diva{}                    &                     & $2.30$                              & $2.96$                               & $1.45$                               & $0.14$                                & $1.41$                                 & $0.10$              & $1.38$              & $0.09$              & $1.25$              & $0.07$              \\
            \divaens{}                 &                     & $\boldsymbol{2.02}$                 & $\boldsymbol{2.54}$                  & $\boldsymbol{1.29}$                  & $\boldsymbol{0.09}$                   & $\boldsymbol{1.28}$                    & $\boldsymbol{0.05}$ & $\boldsymbol{1.24}$ & $\boldsymbol{0.06}$ & $\boldsymbol{1.11}$ & $\boldsymbol{0.04}$ \\
            \myhdashline
            \multicolumn{12}{c}{DINOv3 ViT-H+/16}                                                                                                                                                                                                                                                                                                                               \\
            \myhdashline
            LinearProbe (our)          &                     & $38.45$                             & $4.27$                               & $23.78$                              & $3.14$                                & $12.05$                                & $2.34$              & $2.12$              & $0.27$              & $0.78$              & $0.04$              \\
            \diva{}                    &                     & $1.93$                              & $2.65$                               & $1.07$                               & $0.65$                                & $0.96$                                 & $0.21$              & $0.92$              & $0.09$              & $0.79$              & $0.05$              \\
            \divaens{}                 &                     & $\boldsymbol{1.33}$                 & $\boldsymbol{2.06}$                  & $\boldsymbol{0.87}$                  & $\boldsymbol{0.12}$                   & $\boldsymbol{0.81}$                    & $\boldsymbol{0.06}$ & $\boldsymbol{0.80}$ & $\boldsymbol{0.06}$ & $\boldsymbol{0.71}$ & $\boldsymbol{0.03}$ \\
            \bottomrule
        \end{tabular}
    }
\end{table}
\begin{table}[tbp]
    \caption{Comparison of methods using the same DINO features on CIFAR-100. Error rates (in \%) are reported as mean $\pm$ standard deviation. The best error rates within the same version of DINO and value of $N_l$ are highlighted in bold.}
    \label{tab:backbone_comparison_cifar100}
    \centering
    \resizebox{0.7\linewidth}{!}{
        \begin{tabular}{ l l  r@{$\,\pm\,$}l r@{$\,\pm\,$}l r@{$\,\pm\,$}l r@{$\,\pm\,$}l r@{$\,\pm\,$}l }
            \toprule
            \multirow{3}{*}{Algorithm} &                     & \multicolumn{10}{c}{CIFAR-100}                                                                                                                                                                                                                                                                                    \\
            \cmidrule(lr){3-12}
                                       &                     & \multicolumn{2}{c}{$100$}           & \multicolumn{2}{c}{$200$}            & \multicolumn{2}{c}{$400$}            & \multicolumn{2}{c}{$2500$}            & \multicolumn{2}{c}{$10000$}                                                                                                                           \\
            \cmidrule(lr){3-4} \cmidrule(lr){5-6} \cmidrule(lr){7-8} \cmidrule(lr){9-10} \cmidrule(lr){11-12}
                                       &                     & \multicolumn{2}{c}{$1$ label/class} & \multicolumn{2}{c}{$2$ labels/class} & \multicolumn{2}{c}{$4$ labels/class} & \multicolumn{2}{c}{$25$ labels/class} & \multicolumn{2}{c}{$100$ labels/class}                                                                                                                \\
            \midrule
            \multicolumn{12}{c}{DINOv2 ViT-L/14}                                                                                                                                                                                                                                                                                                                                 \\
            \myhdashline
            SemiOccam                  & \cite{YannEtAl2025} & \multicolumn{2}{c}{--}              & \multicolumn{2}{c}{--}               & $26.59$                              & $1.02$                                & $22.19$                                & $0.81$              & $21.21$              & $0.26$                                                          \\
            LinearProbe (our)          &                     & $40.08$                             & $2.04$                               & $27.67$                              & $1.17$                                & $20.14$                                & $0.75$              & $10.97$              & $0.25$              & $\boldsymbol{8.78}$ & $\boldsymbol{0.17}$ \\
            \diva{}                    &                     & $21.65$                             & $2.03$                               & $16.41$                              & $0.94$                                & $14.05$                                & $0.53$              & $11.53$              & $0.22$              & $10.71$             & $0.18$              \\
            \divaens{}                 &                     & $\boldsymbol{19.58}$                & $\boldsymbol{1.91}$                  & $\boldsymbol{14.69}$                 & $\boldsymbol{0.86}$                   & $\boldsymbol{12.62}$                   & $\boldsymbol{0.48}$ & $\boldsymbol{10.36}$ & $\boldsymbol{0.18}$ & $9.60$              & $0.12$              \\
            \myhdashline
            \multicolumn{12}{c}{DINOv3 ViT-L/16}                                                                                                                                                                                                                                                                                                                                 \\
            \myhdashline
            LinearProbe (our)          &                     & $42.38$                             & $1.84$                               & $29.52$                              & $1.17$                                & $20.89$                                & $0.65$              & $11.09$              & $0.31$              & $\boldsymbol{8.94}$ & $\boldsymbol{0.16}$ \\
            \diva{}                    &                     & $22.70$                             & $1.96$                               & $17.09$                              & $0.94$                                & $14.74$                                & $0.51$              & $12.13$              & $0.22$              & $11.25$             & $0.20$              \\
            \divaens{}                 &                     & $\boldsymbol{20.50}$                & $\boldsymbol{1.94}$                  & $\boldsymbol{15.23}$                 & $\boldsymbol{0.83}$                   & $\boldsymbol{13.06}$                   & $\boldsymbol{0.45}$ & $\boldsymbol{10.70}$ & $\boldsymbol{0.18}$ & $9.80$              & $0.13$              \\
            \myhdashline
            \multicolumn{12}{c}{DINOv3 ViT-H+/16}                                                                                                                                                                                                                                                                                                                                \\
            \myhdashline
            LinearProbe (our)          &                     & $37.86$                             & $1.45$                               & $25.99$                              & $1.38$                                & $18.16$                                & $0.81$              & $9.16$               & $0.25$              & $\boldsymbol{7.23}$ & $\boldsymbol{0.17}$ \\
            \diva{}                    &                     & $19.11$                             & $2.20$                               & $14.26$                              & $0.89$                                & $12.32$                                & $0.49$              & $10.02$              & $0.20$              & $9.28$              & $0.15$              \\
            \divaens{}                 &                     & $\boldsymbol{17.03}$                & $\boldsymbol{2.07}$                  & $\boldsymbol{12.78}$                 & $\boldsymbol{0.79}$                   & $\boldsymbol{11.05}$                   & $\boldsymbol{0.43}$ & $\boldsymbol{9.09}$  & $\boldsymbol{0.18}$ & $8.45$              & $0.12$              \\
            \bottomrule
        \end{tabular}
    }
\end{table}
\begin{table}[tbp]
    \caption{Comparison of methods using the same DINO features on STL-10. Error rates (in \%) are reported as mean $\pm$ standard deviation. The best error rates within the same version of DINO and value of $N_l$ are highlighted in bold.}
    \label{tab:backbone_comparison_stl10}
    \centering
    \resizebox{0.7\linewidth}{!}{
        \begin{tabular}{ l l  r@{$\,\pm\,$}l r@{$\,\pm\,$}l r@{$\,\pm\,$}l r@{$\,\pm\,$}l r@{$\,\pm\,$}l }
            \toprule
            \multirow{3}{*}{Algorithm} &                     & \multicolumn{10}{c}{STL-10}                                                                                                                                                                                                                                                                                      \\
            \cmidrule(lr){3-12}
                                       &                     & \multicolumn{2}{c}{$10$}            & \multicolumn{2}{c}{$20$}             & \multicolumn{2}{c}{$40$}             & \multicolumn{2}{c}{$250$}             & \multicolumn{2}{c}{$1000$}                                                                                                                           \\
            \cmidrule(lr){3-4} \cmidrule(lr){5-6} \cmidrule(lr){7-8} \cmidrule(lr){9-10} \cmidrule(lr){11-12}
                                       &                     & \multicolumn{2}{c}{$1$ label/class} & \multicolumn{2}{c}{$2$ labels/class} & \multicolumn{2}{c}{$4$ labels/class} & \multicolumn{2}{c}{$25$ labels/class} & \multicolumn{2}{c}{$100$ labels/class}                                                                                                               \\
            \midrule
            \multicolumn{12}{c}{DINOv2 ViT-L/14}                                                                                                                                                                                                                                                                                                                                \\
            \myhdashline
            SemiOccam                  & \cite{YannEtAl2025} & \multicolumn{2}{c}{--}              & \multicolumn{2}{c}{--}               & $4.57$                               & $0.24$                                & $4.43$                                 & $0.08$              & $4.15$              & $0.07$                                                          \\
            LinearProbe (our)          &                     & $44.27$                             & $3.46$                               & $31.58$                              & $3.60$                                & $20.44$                                & $2.46$              & $2.82$              & $0.47$              & $0.71$              & $0.11$              \\
            \diva{}                    &                     & $2.93$                              & $2.47$                               & $1.80$                               & $1.36$                                & $1.42$                                 & $0.76$              & $0.84$              & $0.22$              & $0.63$              & $0.12$              \\
            \divaens{}                 &                     & $\boldsymbol{1.35}$                 & $\boldsymbol{1.09}$                  & $\boldsymbol{1.01}$                  & $\boldsymbol{0.88}$                   & $\boldsymbol{0.89}$                    & $\boldsymbol{0.30}$ & $\boldsymbol{0.70}$ & $\boldsymbol{0.19}$ & $\boldsymbol{0.56}$ & $\boldsymbol{0.09}$ \\
            \myhdashline
            \multicolumn{12}{c}{DINOv3 ViT-L/16}                                                                                                                                                                                                                                                                                                                                \\
            \myhdashline
            LinearProbe (our)          &                     & $41.23$                             & $3.81$                               & $30.17$                              & $2.72$                                & $19.24$                                & $2.46$              & $3.45$              & $0.58$              & $0.75$              & $0.11$              \\
            \diva{}                    &                     & $1.80$                              & $2.33$                               & $1.14$                               & $0.53$                                & $1.06$                                 & $0.35$              & $0.89$              & $0.18$              & $0.71$              & $0.10$              \\
            \divaens{}                 &                     & $\boldsymbol{1.44}$                 & $\boldsymbol{2.19}$                  & $\boldsymbol{0.92}$                  & $\boldsymbol{0.32}$                   & $\boldsymbol{0.89}$                    & $\boldsymbol{0.26}$ & $\boldsymbol{0.75}$ & $\boldsymbol{0.14}$ & $\boldsymbol{0.59}$ & $\boldsymbol{0.07}$ \\
            \myhdashline
            \multicolumn{12}{c}{DINOv3 ViT-H+/16}                                                                                                                                                                                                                                                                                                                               \\
            \myhdashline
            LinearProbe (our)          &                     & $55.50$                             & $4.30$                               & $43.14$                              & $3.69$                                & $29.35$                                & $3.19$              & $5.82$              & $0.71$              & $1.39$              & $0.18$              \\
            \diva{}                    &                     & $12.32$                             & $4.73$                               & $8.12$                               & $2.82$                                & $5.96$                                 & $1.88$              & $2.33$              & $0.55$              & $1.46$              & $0.23$              \\
            \divaens{}                 &                     & $\boldsymbol{9.03}$                 & $\boldsymbol{4.22}$                  & $\boldsymbol{5.23}$                  & $\boldsymbol{1.85}$                   & $\boldsymbol{3.83}$                    & $\boldsymbol{1.30}$ & $\boldsymbol{1.65}$ & $\boldsymbol{0.40}$ & $\boldsymbol{0.96}$ & $\boldsymbol{0.14}$ \\
            \bottomrule
        \end{tabular}
    }
\end{table}
\begin{table}[htbp]
    \caption{Comparison of methods using the same DINO features on ImageNet-1k. Error rates (in \%) are reported as mean $\pm$ standard deviation. No standard deviations are given in \cite{RothenbergerEtAl2023}. The best error rates within the same version of DINO and value of $N_l$ are highlighted in bold.}
    \label{tab:backbone_comparison_imagenet}
    \centering
    \resizebox{0.7\linewidth}{!}{
        \begin{tabular}{ l l  r@{$\,\pm\,$}l r@{$\,\pm\,$}l r@{$\,\pm\,$}l R{3.2em}@{$\,\pm\,$}L{3.2em} R{3.2em}@{$\,\pm\,$}L{3.2em} R{3.2em}@{$\,\pm\,$}L{3.2em} }
            \toprule
            \multirow{3}{*}{Algorithm} &                             & \multicolumn{12}{c}{ImageNet-1k}                                                                                                                                                                                                                                                                                                                                                                          \\
            \cmidrule(lr){3-14}
                                       &                             & \multicolumn{2}{c}{$1000$}          & \multicolumn{2}{c}{$2000$}           & \multicolumn{2}{c}{$5000$}           & \multicolumn{2}{c}{$12811$ (\SI{1}{\%})}      & \multicolumn{2}{c}{$64058$ (\SI{5}{\%})}      & \multicolumn{2}{c}{$128116$ (\SI{10}{\%})}                                                                                                                                            \\
            \cmidrule(lr){3-4} \cmidrule(lr){5-6} \cmidrule(lr){7-8} \cmidrule(lr){9-10} \cmidrule(lr){11-12} \cmidrule(lr){13-14}
                                       &                             & \multicolumn{2}{c}{$1$ label/class} & \multicolumn{2}{c}{$2$ labels/class} & \multicolumn{2}{c}{$5$ labels/class} & \multicolumn{2}{c}{$\approx 13$ labels/class} & \multicolumn{2}{c}{$\approx 64$ labels/class} & \multicolumn{2}{c}{$\approx 128$ labels/class}                                                                                                                                        \\
            \midrule
            \multicolumn{14}{c}{DINOv2 ViT-L/14}                                                                                                                                                                                                                                                                                                                                                                                                                                 \\
            \myhdashline
            MLP                        & \cite{RothenbergerEtAl2023} & \multicolumn{2}{c}{--}              & \multicolumn{2}{c}{--}               & \multicolumn{2}{c}{--}               & \multicolumn{2}{c}{$\boldsymbol{21.60}$}      & \multicolumn{2}{c}{--}                        & \multicolumn{2}{c}{$17.30$}                                                                                                                                                           \\
            LinearProbe                & \cite{RothenbergerEtAl2023} & \multicolumn{2}{c}{--}              & \multicolumn{2}{c}{--}               & \multicolumn{2}{c}{--}               & \multicolumn{2}{c}{$21.90$}                   & \multicolumn{2}{c}{--}                        & \multicolumn{2}{c}{$\boldsymbol{17.10}$}                                                                                                                                              \\
            LinearProbe (our)          &                             & $42.98$                             & $0.55$                               & $33.52$                              & $0.37$                                        & $26.48$                                       & $0.25$                                         & $22.55$              & $0.20$              & $\boldsymbol{20.23}$ & $\boldsymbol{0.13}$ & $19.49$              & $0.11$              \\
            \diva{}                    &                             & $36.90$                             & $0.75$                               & $30.84$                              & $0.43$                                        & $26.31$                                       & $0.24$                                         & $23.70$              & $0.15$              & $21.04$              & $0.11$              & $20.31$              & $0.10$              \\
            \divaens{}                 &                             & $\boldsymbol{36.26}$                & $\boldsymbol{0.72}$                  & $\boldsymbol{30.33}$                 & $\boldsymbol{0.42}$                           & $\boldsymbol{25.88}$                          & $\boldsymbol{0.24}$                            & $23.29$              & $0.14$              & $20.64$              & $0.09$              & $19.90$              & $0.07$              \\
            \myhdashline
            \multicolumn{14}{c}{DINOv3 ViT-L/16}                                                                                                                                                                                                                                                                                                                                                                                                                                 \\
            \myhdashline
            LinearProbe (our)          &                             & $44.71$                             & $0.53$                               & $32.50$                              & $0.34$                                        & $23.91$                                       & $0.25$                                         & $19.82$              & $0.18$              & $18.57$              & $0.17$              & $17.84$              & $0.10$              \\
            \diva{}                    &                             & $33.37$                             & $0.72$                               & $27.17$                              & $0.41$                                        & $22.67$                                       & $0.23$                                         & $20.21$              & $0.13$              & $18.03$              & $0.08$              & $17.49$              & $0.08$              \\
            \divaens{}                 &                             & $\boldsymbol{32.39}$                & $\boldsymbol{0.73}$                  & $\boldsymbol{26.34}$                 & $\boldsymbol{0.41}$                           & $\boldsymbol{22.01}$                          & $\boldsymbol{0.23}$                            & $\boldsymbol{19.62}$ & $\boldsymbol{0.12}$ & $\boldsymbol{17.50}$ & $\boldsymbol{0.07}$ & $\boldsymbol{16.94}$ & $\boldsymbol{0.07}$ \\
            \myhdashline
            \multicolumn{14}{c}{DINOv3 ViT-H+/16}                                                                                                                                                                                                                                                                                                                                                                                                                                \\
            \myhdashline
            LinearProbe (our)          &                             & $40.32$                             & $0.65$                               & $29.47$                              & $0.36$                                        & $22.42$                                       & $0.24$                                         & $19.19$              & $0.20$              & $17.26$              & $0.13$              & $16.51$              & $0.11$              \\
            \diva{}                    &                             & $30.94$                             & $0.72$                               & $24.44$                              & $0.42$                                        & $20.35$                                       & $0.21$                                         & $18.40$              & $0.12$              & $16.65$              & $0.08$              & $16.18$              & $0.07$              \\
            \divaens{}                 &                             & $\boldsymbol{30.12}$                & $\boldsymbol{0.74}$                  & $\boldsymbol{23.83}$                 & $\boldsymbol{0.40}$                           & $\boldsymbol{19.89}$                          & $\boldsymbol{0.21}$                            & $\boldsymbol{18.02}$ & $\boldsymbol{0.11}$ & $\boldsymbol{16.31}$ & $\boldsymbol{0.07}$ & $\boldsymbol{15.85}$ & $\boldsymbol{0.05}$ \\
            \bottomrule
        \end{tabular}
    }
\end{table}

The results show that \divaens{} consistently achieves the lowest error rates for few labels, regardless of the DINO model and underlying backbone architecture used.
The performance gains of \divaens{} compared to other methods are particularly substantial for less or equal five labels per class.
For instance, with four labels per class, \divaens{} has an error rate of 0.78\% on CIFAR-10 compared to 3.47\% of SemiOccam (see \cref{tab:backbone_comparison_cifar10}, values of SemiOccam are taken from the corresponding publication \cite{YannEtAl2025}).
On CIFAR-100, \divaens{} achieves an error rate of 12.6\% with four labeled examples per class, compared to 26.6\% for SemiOccam (see \cref{tab:backbone_comparison_cifar100}).
Also our own linear probes have substantially higher error rates than \divaens{}.

The performance gap between \divaens{} and other approaches decreases as the number of labeled examples per class increases.
Nevertheless, \divaens{} still achieves the lowest error rates with 25 labeled examples per class and, in many settings, even with up to 100 or 128 labeled examples per class.
However, in the high-label regime ($\geq$100 labeled examples per class), other approaches including linear probe increasingly become competitive and, for some backbone architectures, even achieve lower error rates than \divaens{} (see, e.g., \cref{tab:backbone_comparison_imagenet}).

Overall, the results of \cref{tab:backbone_comparison_cifar10,tab:backbone_comparison_cifar100,tab:backbone_comparison_stl10,tab:backbone_comparison_imagenet} show that both the high-quality DINOv3 feature representations and the GSSL ensemble are key to achieving strong classification performance  in low-label regimes.

\subsection{Results with Alternative Backbones and DINO Models}
\label[appendix]{appendix:alternative_backbones}

The choice of backbone architecture and model size influences the quality of the resulting embeddings and, consequently, the performance of \divaens{}, which relies on these embeddings as an integral component.
In our main experiments (see \cref{sec:results}), we evaluated \divaens{} using DINOv3 with ViT-L/16 and ViT-H+/16 backbones.
In this section, we extend this evaluation to the DINOv2 model as well as to additional backbone architectures, considering both ViT-based and CNN-based backbones.
The results are reported in terms of Top-1 error rates in \cref{tab:diva-top-1}.
Additionally, we provide the corresponding Top-5 error rates in \cref{tab:diva-top-5}.

\begin{table*}[htbp]
    \caption{Top-1 error rates (in \%) of our proposed \divaens{} method using DINOv2 and DINOv3 with different underlying backbones on CIFAR-10, CIFAR-100, STL-10 and ImageNet-1k for varying numbers of labeled data points.}
    \label{tab:diva-top-1}
    \centering
    \resizebox{\linewidth}{!}{
        \begin{tabular}{l r r@{$\,\pm\,$}l r@{$\,\pm\,$}l r@{$\,\pm\,$}l r@{$\,\pm\,$}l r@{$\,\pm\,$}l r@{$\,\pm\,$}l r@{$\,\pm\,$}l r@{$\,\pm\,$}l r@{$\,\pm\,$}l r@{$\,\pm\,$}l r@{$\,\pm\,$}l r@{$\,\pm\,$}l r@{$\,\pm\,$}l r@{$\,\pm\,$}l }
            \toprule
            \multirow{3}{*}{Dataset}     & \multirow{3}{*}{$N_l$} & \multicolumn{8}{c}{DINOv2}   & \multicolumn{20}{c}{DINOv3}                                                                                                                                                                                                                                                                                                                                                                                                                                                                                                                                                                                                                    \\
            \cmidrule(lr){3-10} \cmidrule(lr){11-30}
                                         &                        & \multicolumn{2}{c}{ViT-S/14} & \multicolumn{2}{c}{ViT-B/14} & \multicolumn{2}{c}{ViT-L/14} & \multicolumn{2}{c}{ViT-g/14}  & \multicolumn{2}{c}{ViT-S/16} & \multicolumn{2}{c}{ViT-S+/16} & \multicolumn{2}{c}{ViT-B/16} & \multicolumn{2}{c}{ViT-L/16} & \multicolumn{2}{c}{ViT-H+/16} & \multicolumn{2}{c}{ViT-7B/16} & \multicolumn{2}{c}{ConvNext-T} & \multicolumn{2}{c}{ConvNext-S} & \multicolumn{2}{c}{ConvNext-B} & \multicolumn{2}{c}{ConvNext-L}                                                                                                                                                                                                                   \\
                                         &                        & \multicolumn{2}{c}{$21$\,M}  & \multicolumn{2}{c}{$86$\,M}  & \multicolumn{2}{c}{$300$\,M} & \multicolumn{2}{c}{$1100$\,M} & \multicolumn{2}{c}{$21$\,M}  & \multicolumn{2}{c}{$29$\,M}   & \multicolumn{2}{c}{$86$\,M}  & \multicolumn{2}{c}{$300$\,M} & \multicolumn{2}{c}{$840$\,M}  & \multicolumn{2}{c}{$6716$\,M} & \multicolumn{2}{c}{$29$\,M}    & \multicolumn{2}{c}{$50$\,M}    & \multicolumn{2}{c}{$89$\,M}    & \multicolumn{2}{c}{$198$\,M}                                                                                                                                                                                                                     \\
            \midrule
            \multirow{4}{*}{CIFAR-10}    & 10                     & $8.42$                       & $4.73$                       & $3.46$                       & $3.23$                        & $1.24$                       & $1.95$                        & $1.31$                       & $2.05$                       & $10.95$                       & $5.38$                        & $8.99$                         & $4.94$                         & $5.22$                         & $3.78$                         & $2.02$              & $2.54$              & $1.33$               & $2.06$              & $1.32$               & $2.30$              & $15.30$ & $6.17$ & $7.86$  & $5.09$ & $6.30$  & $4.49$ & $4.72$  & $3.96$ \\
                                         & 20                     & $6.08$                       & $2.07$                       & $2.34$                       & $0.48$                        & $0.81$                       & $0.12$                        & $0.85$                       & $0.11$                       & $8.29$                        & $2.53$                        & $6.22$                         & $1.98$                         & $3.40$                         & $0.64$                         & $1.29$              & $0.09$              & $0.87$               & $0.12$              & $\boldsymbol{0.76}$  & $\boldsymbol{0.14}$ & $11.14$ & $3.14$ & $5.22$  & $2.02$ & $3.83$  & $0.55$ & $2.67$  & $0.48$ \\
                                         & 40                     & $4.84$                       & $0.54$                       & $2.16$                       & $0.14$                        & $0.78$                       & $0.06$                        & $0.83$                       & $0.09$                       & $6.54$                        & $1.09$                        & $5.00$                         & $0.78$                         & $3.08$                         & $0.20$                         & $1.28$              & $0.05$              & $0.81$               & $0.06$              & $\boldsymbol{0.70}$  & $\boldsymbol{0.07}$ & $9.04$  & $0.92$ & $4.57$  & $0.37$ & $3.60$  & $0.37$ & $2.50$  & $0.14$ \\
                                         & 250                    & $4.14$                       & $0.16$                       & $1.96$                       & $0.12$                        & $0.78$                       & $0.05$                        & $0.83$                       & $0.08$                       & $5.28$                        & $0.20$                        & $4.16$                         & $0.18$                         & $2.75$                         & $0.18$                         & $1.24$              & $0.06$              & $0.80$               & $0.06$              & $\boldsymbol{0.69}$  & $\boldsymbol{0.06}$ & $7.95$  & $0.20$ & $4.36$  & $0.16$ & $3.49$  & $0.13$ & $2.49$  & $0.13$ \\
                                         & 4000                   & $3.47$                       & $0.07$                       & $1.72$                       & $0.05$                        & $0.74$                       & $0.03$                        & $0.73$                       & $0.04$                       & $4.35$                        & $0.10$                        & $3.45$                         & $0.08$                         & $2.32$                         & $0.07$                         & $1.11$              & $0.04$              & $0.71$               & $0.03$              & $\boldsymbol{0.60}$  & $\boldsymbol{0.03}$ & $7.03$  & $0.10$ & $3.93$  & $0.08$ & $3.15$  & $0.07$ & $2.28$  & $0.06$ \\
            \midrule
            \multirow{4}{*}{CIFAR-100}   & 100                    & $37.13$                      & $2.17$                       & $26.08$                      & $2.11$                        & $19.58$                      & $1.91$                        & $18.50$                      & $1.85$                       & $42.35$                       & $2.24$                        & $37.89$                        & $2.47$                         & $32.07$                        & $2.09$                         & $20.50$             & $1.94$              & $17.03$              & $2.07$              & $\boldsymbol{16.34}$ & $\boldsymbol{1.85}$ & $45.65$ & $2.26$ & $34.98$ & $2.28$ & $30.81$ & $2.19$ & $29.05$ & $2.35$ \\
                                         & 200                    & $29.48$                      & $1.30$                       & $19.83$                      & $0.97$                        & $14.69$                      & $0.86$                        & $14.01$                      & $0.87$                       & $33.99$                       & $1.31$                        & $30.05$                        & $1.29$                         & $24.81$                        & $1.03$                         & $15.23$             & $0.83$              & $12.78$              & $0.79$              & $\boldsymbol{11.99}$ & $\boldsymbol{0.82}$ & $37.30$ & $1.37$ & $27.58$ & $1.29$ & $23.74$ & $1.23$ & $22.02$ & $1.15$ \\
                                         & 400                    & $25.09$                      & $0.64$                       & $16.88$                      & $0.57$                        & $12.63$                      & $0.48$                        & $12.17$                      & $0.48$                       & $28.69$                       & $0.77$                        & $25.52$                        & $0.74$                         & $21.14$                        & $0.61$                         & $13.06$             & $0.45$              & $11.05$              & $0.43$              & $\boldsymbol{9.95}$  & $\boldsymbol{0.38}$ & $32.16$ & $0.87$ & $23.79$ & $0.66$ & $20.55$ & $0.51$ & $19.01$ & $0.52$ \\
                                         & 2500                   & $20.06$                      & $0.24$                       & $13.78$                      & $0.18$                        & $10.36$                      & $0.18$                        & $9.94$                       & $0.16$                       & $22.27$                       & $0.29$                        & $19.85$                        & $0.25$                         & $16.72$                        & $0.23$                         & $10.70$             & $0.18$              & $9.09$               & $0.18$              & $\boldsymbol{7.81}$  & $\boldsymbol{0.16}$ & $26.53$ & $0.25$ & $20.03$ & $0.21$ & $17.51$ & $0.21$ & $15.97$ & $0.20$ \\
                                         & 10000                  & $18.49$                      & $0.21$                       & $12.78$                      & $0.14$                        & $9.60$                       & $0.12$                        & $9.22$                       & $0.11$                       & $20.42$                       & $0.23$                        & $18.22$                        & $0.20$                         & $15.29$                        & $0.18$                         & $9.80$              & $0.13$              & $8.45$               & $0.12$              & $\boldsymbol{7.15}$  & $\boldsymbol{0.12}$ & $24.76$ & $0.18$ & $18.71$ & $0.18$ & $16.42$ & $0.15$ & $15.02$ & $0.17$ \\
            \midrule
            \multirow{4}{*}{STL-10}      & 10                     & $2.89$                       & $2.72$                       & $1.59$                       & $2.09$                        & $\boldsymbol{1.36}$          & $\boldsymbol{1.09}$           & $6.55$                       & $3.31$                       & $4.64$                        & $3.46$                        & $3.23$                         & $3.30$                         & $2.32$                         & $2.17$                         & $1.44$              & $2.19$              & $9.03$               & $4.23$              & $12.65$              & $3.51$              & $2.51$  & $2.60$ & $2.41$  & $2.47$ & $4.85$  & $3.50$ & $6.36$  & $3.68$ \\
                                         & 20                     & $1.81$                       & $0.82$                       & $1.04$                       & $0.85$                        & $1.01$                       & $0.88$                        & $3.67$                       & $1.78$                       & $2.76$                        & $0.98$                        & $1.82$                         & $0.65$                         & $1.25$                         & $0.97$                         & $\boldsymbol{0.92}$ & $\boldsymbol{0.32}$ & $5.23$               & $1.85$              & $8.06$               & $3.00$              & $1.53$  & $0.61$ & $1.39$  & $0.70$ & $3.14$  & $0.96$ & $4.16$  & $2.00$ \\
                                         & 40                     & $1.55$                       & $0.27$                       & $0.93$                       & $0.26$                        & $\boldsymbol{0.89}$          & $\boldsymbol{0.30}$           & $2.89$                       & $1.28$                       & $2.26$                        & $0.32$                        & $1.53$                         & $0.25$                         & $1.08$                         & $0.21$                         & $\boldsymbol{0.89}$ & $\boldsymbol{0.26}$ & $3.83$               & $1.30$              & $5.64$               & $2.38$              & $1.38$  & $0.19$ & $1.19$  & $0.40$ & $2.48$  & $0.66$ & $3.34$  & $1.18$ \\
                                         & 250                    & $1.25$                       & $0.15$                       & $0.84$                       & $0.13$                        & $\boldsymbol{0.70}$          & $\boldsymbol{0.19}$           & $1.10$                       & $0.30$                       & $1.86$                        & $0.18$                        & $1.27$                         & $0.13$                         & $0.97$                         & $0.12$                         & $0.75$              & $0.14$              & $1.65$               & $0.40$              & $1.42$               & $0.42$              & $1.27$  & $0.10$ & $0.98$  & $0.17$ & $1.63$  & $0.31$ & $1.85$  & $0.30$ \\
                                         & 1000                   & $1.07$                       & $0.08$                       & $0.71$                       & $0.07$                        & $\boldsymbol{0.56}$          & $\boldsymbol{0.09}$           & $0.67$                       & $0.16$                       & $1.59$                        & $0.12$                        & $1.11$                         & $0.09$                         & $0.83$                         & $0.08$                         & $0.59$              & $0.07$              & $0.96$               & $0.14$              & $0.80$               & $0.10$              & $1.13$  & $0.08$ & $0.81$  & $0.07$ & $1.27$  & $0.10$ & $1.37$  & $0.14$ \\
            \midrule
            \multirow{6}{*}{ImageNet-1k} & 1000                   & $49.11$                      & $0.69$                       & $40.32$                      & $0.75$                        & $36.26$                      & $0.72$                        & $36.65$                      & $0.80$                       & $53.59$                       & $0.66$                        & $49.34$                        & $0.67$                         & $42.46$                        & $0.67$                         & $32.39$             & $0.73$              & $\boldsymbol{30.12}$ & $\boldsymbol{0.74}$ & $32.32$              & $0.61$              & $46.12$ & $0.70$ & $38.28$ & $0.75$ & $36.23$ & $0.72$ & $35.28$ & $0.73$ \\
                                         & 2000                   & $42.46$                      & $0.47$                       & $34.02$                      & $0.42$                        & $30.33$                      & $0.42$                        & $30.79$                      & $0.44$                       & $46.29$                       & $0.46$                        & $42.13$                        & $0.44$                         & $35.66$                        & $0.43$                         & $26.34$             & $0.41$              & $\boldsymbol{23.83}$ & $\boldsymbol{0.40}$ & $25.14$              & $0.41$              & $39.23$ & $0.39$ & $31.49$ & $0.47$ & $29.37$ & $0.40$ & $28.45$ & $0.41$ \\
                                         & 5000                   & $35.97$                      & $0.30$                       & $29.00$                      & $0.25$                        & $25.88$                      & $0.24$                        & $26.52$                      & $0.26$                       & $38.79$                       & $0.29$                        & $35.17$                        & $0.26$                         & $29.68$                        & $0.25$                         & $22.01$             & $0.23$              & $\boldsymbol{19.89}$ & $\boldsymbol{0.21}$ & $20.55$              & $0.22$              & $33.09$ & $0.21$ & $26.64$ & $0.21$ & $24.94$ & $0.22$ & $24.17$ & $0.19$ \\
                                         & 12811 (1 \%)           & $31.75$                      & $0.18$                       & $25.97$                      & $0.14$                        & $23.29$                      & $0.14$                        & $23.93$                      & $0.17$                       & $33.89$                       & $0.17$                        & $30.75$                        & $0.16$                         & $26.04$                        & $0.16$                         & $19.62$             & $0.12$              & $\boldsymbol{18.02}$ & $\boldsymbol{0.11}$ & $18.46$              & $0.11$              & $29.52$ & $0.15$ & $24.11$ & $0.14$ & $22.77$ & $0.13$ & $22.09$ & $0.13$ \\
                                         & 64058 (5 \%)           & $27.47$                      & $0.09$                       & $22.84$                      & $0.08$                        & $20.64$                      & $0.09$                        & $21.11$                      & $0.08$                       & $28.97$                       & $0.09$                        & $26.31$                        & $0.10$                         & $22.30$                        & $0.10$                         & $17.50$             & $0.07$              & $\boldsymbol{16.31}$ & $\boldsymbol{0.07}$ & $16.65$              & $0.07$              & $26.18$ & $0.09$ & $21.84$ & $0.08$ & $20.70$ & $0.07$ & $20.09$ & $0.07$ \\
                                         & 128116 (10 \%)         & $26.36$                      & $0.08$                       & $22.01$                      & $0.07$                        & $19.90$                      & $0.07$                        & $20.26$                      & $0.07$                       & $27.70$                       & $0.07$                        & $25.16$                        & $0.07$                         & $21.32$                        & $0.06$                         & $16.94$             & $0.07$              & $\boldsymbol{15.85}$ & $\boldsymbol{0.05}$ & $16.17$              & $0.05$              & $25.30$ & $0.07$ & $21.23$ & $0.06$ & $20.08$ & $0.06$ & $19.53$ & $0.07$ \\
            \bottomrule
        \end{tabular}
    }
\end{table*}

\begin{table*}[htbp]
    \caption{Top-5 error rates (in \%) of our proposed \divaens{} method using DINOv2 and DINOv3 with different underlying backbones on CIFAR-10, CIFAR-100, STL-10 and ImageNet-1k for varying numbers of labeled data points.}
    \label{tab:diva-top-5}
    \centering
    \resizebox{\linewidth}{!}{
        \begin{tabular}{l r r@{$\,\pm\,$}l r@{$\,\pm\,$}l r@{$\,\pm\,$}l r@{$\,\pm\,$}l r@{$\,\pm\,$}l r@{$\,\pm\,$}l r@{$\,\pm\,$}l r@{$\,\pm\,$}l r@{$\,\pm\,$}l r@{$\,\pm\,$}l r@{$\,\pm\,$}l r@{$\,\pm\,$}l r@{$\,\pm\,$}l r@{$\,\pm\,$}l }
            \toprule
            \multirow{3}{*}{Dataset}     & \multirow{3}{*}{$N_l$} & \multicolumn{8}{c}{DINOv2}   & \multicolumn{20}{c}{DINOv3}                                                                                                                                                                                                                                                                                                                                                                                                                                                                                                                                                                                                                   \\
            \cmidrule(lr){3-10} \cmidrule(lr){11-30}
                                         &                        & \multicolumn{2}{c}{ViT-S/14} & \multicolumn{2}{c}{ViT-B/14} & \multicolumn{2}{c}{ViT-L/14} & \multicolumn{2}{c}{ViT-g/14}  & \multicolumn{2}{c}{ViT-S/16} & \multicolumn{2}{c}{ViT-S+/16} & \multicolumn{2}{c}{ViT-B/16} & \multicolumn{2}{c}{ViT-L/16} & \multicolumn{2}{c}{ViT-H+/16} & \multicolumn{2}{c}{ViT-7B/16} & \multicolumn{2}{c}{ConvNext-T} & \multicolumn{2}{c}{ConvNext-S} & \multicolumn{2}{c}{ConvNext-B} & \multicolumn{2}{c}{ConvNext-L}                                                                                                                                                                                                                  \\
                                         &                        & \multicolumn{2}{c}{$21$\,M}  & \multicolumn{2}{c}{$86$\,M}  & \multicolumn{2}{c}{$300$\,M} & \multicolumn{2}{c}{$1100$\,M} & \multicolumn{2}{c}{$21$\,M}  & \multicolumn{2}{c}{$29$\,M}   & \multicolumn{2}{c}{$86$\,M}  & \multicolumn{2}{c}{$300$\,M} & \multicolumn{2}{c}{$840$\,M}  & \multicolumn{2}{c}{$6716$\,M} & \multicolumn{2}{c}{$29$\,M}    & \multicolumn{2}{c}{$50$\,M}    & \multicolumn{2}{c}{$89$\,M}    & \multicolumn{2}{c}{$198$\,M}                                                                                                                                                                                                                    \\
            \midrule
            \multirow{4}{*}{CIFAR-10}    & 10                     & $0.30$                       & $0.62$                       & $0.15$                       & $0.05$                        & $0.08$                       & $0.01$                        & $\boldsymbol{0.05}$          & $\boldsymbol{0.01}$          & $0.46$                        & $1.26$                        & $0.40$                         & $1.27$                         & $0.19$                         & $1.00$                         & $\boldsymbol{0.05}$ & $\boldsymbol{0.01}$ & $0.15$               & $0.99$              & $0.13$              & $0.99$              & $0.95$  & $1.47$ & $0.42$  & $0.05$ & $0.26$  & $0.05$ & $0.24$  & $0.22$ \\
                                         & 20                     & $0.18$                       & $0.05$                       & $0.14$                       & $0.03$                        & $0.08$                       & $0.02$                        & $0.05$                       & $0.01$                       & $0.20$                        & $0.08$                        & $0.15$                         & $0.04$                         & $0.08$                         & $0.02$                         & $0.05$              & $0.01$              & $0.05$               & $0.01$              & $\boldsymbol{0.03}$ & $\boldsymbol{0.01}$ & $0.67$  & $0.08$ & $0.40$  & $0.04$ & $0.26$  & $0.05$ & $0.20$  & $0.02$ \\
                                         & 40                     & $0.16$                       & $0.02$                       & $0.14$                       & $0.03$                        & $0.08$                       & $0.02$                        & $0.04$                       & $0.01$                       & $0.14$                        & $0.03$                        & $0.13$                         & $0.02$                         & $0.06$                         & $0.02$                         & $0.05$              & $0.01$              & $0.05$               & $0.01$              & $\boldsymbol{0.03}$ & $\boldsymbol{0.01}$ & $0.65$  & $0.07$ & $0.38$  & $0.03$ & $0.26$  & $0.03$ & $0.20$  & $0.02$ \\
                                         & 250                    & $0.15$                       & $0.02$                       & $0.12$                       & $0.03$                        & $0.06$                       & $0.02$                        & $0.04$                       & $0.01$                       & $0.12$                        & $0.03$                        & $0.12$                         & $0.02$                         & $0.07$                         & $0.03$                         & $0.06$              & $0.01$              & $0.05$               & $0.01$              & $\boldsymbol{0.03}$ & $\boldsymbol{0.01}$ & $0.57$  & $0.05$ & $0.36$  & $0.05$ & $0.25$  & $0.04$ & $0.17$  & $0.03$ \\
                                         & 4000                   & $0.18$                       & $0.03$                       & $0.13$                       & $0.02$                        & $0.06$                       & $0.02$                        & $\boldsymbol{0.05}$          & $\boldsymbol{0.01}$          & $0.15$                        & $0.03$                        & $0.15$                         & $0.02$                         & $0.10$                         & $0.03$                         & $0.09$              & $0.02$              & $0.07$               & $0.02$              & $\boldsymbol{0.05}$ & $\boldsymbol{0.02}$ & $0.62$  & $0.06$ & $0.40$  & $0.05$ & $0.29$  & $0.04$ & $0.21$  & $0.03$ \\
            \midrule
            \multirow{4}{*}{CIFAR-100}   & 100                    & $12.54$                      & $1.70$                       & $7.03$                       & $1.48$                        & $4.68$                       & $1.19$                        & $4.00$                       & $1.01$                       & $15.28$                       & $1.69$                        & $12.64$                        & $1.65$                         & $9.95$                         & $1.84$                         & $4.62$              & $1.21$              & $3.99$               & $1.18$              & $\boldsymbol{3.43}$ & $\boldsymbol{1.12}$ & $20.31$ & $2.11$ & $13.04$ & $1.78$ & $11.38$ & $1.79$ & $10.33$ & $1.78$ \\
                                         & 200                    & $7.96$                       & $0.67$                       & $4.20$                       & $0.43$                        & $2.90$                       & $0.34$                        & $2.58$                       & $0.34$                       & $10.43$                       & $0.87$                        & $8.21$                         & $0.74$                         & $6.09$                         & $0.67$                         & $2.73$              & $0.28$              & $2.48$               & $0.29$              & $\boldsymbol{2.18}$ & $\boldsymbol{0.32}$ & $14.32$ & $1.03$ & $8.46$  & $0.79$ & $7.36$  & $0.71$ & $6.57$  & $0.64$ \\
                                         & 400                    & $6.56$                       & $0.31$                       & $3.70$                       & $0.15$                        & $2.64$                       & $0.17$                        & $2.29$                       & $0.16$                       & $8.27$                        & $0.44$                        & $6.72$                         & $0.35$                         & $5.12$                         & $0.30$                         & $2.55$              & $0.17$              & $2.28$               & $0.18$              & $\boldsymbol{1.86}$ & $\boldsymbol{0.16}$ & $11.95$ & $0.48$ & $7.40$  & $0.33$ & $6.56$  & $0.26$ & $5.94$  & $0.25$ \\
                                         & 2500                   & $5.31$                       & $0.14$                       & $3.27$                       & $0.12$                        & $2.40$                       & $0.08$                        & $2.09$                       & $0.09$                       & $5.91$                        & $0.16$                        & $5.04$                         & $0.13$                         & $4.11$                         & $0.11$                         & $2.36$              & $0.10$              & $2.08$               & $0.09$              & $\boldsymbol{1.55}$ & $\boldsymbol{0.09}$ & $9.84$  & $0.19$ & $6.64$  & $0.17$ & $6.04$  & $0.14$ & $5.41$  & $0.13$ \\
                                         & 10000                  & $4.52$                       & $0.10$                       & $2.87$                       & $0.08$                        & $2.12$                       & $0.07$                        & $1.82$                       & $0.08$                       & $4.93$                        & $0.12$                        & $4.24$                         & $0.12$                         & $3.47$                         & $0.08$                         & $2.06$              & $0.08$              & $1.81$               & $0.08$              & $\boldsymbol{1.32}$ & $\boldsymbol{0.06}$ & $8.40$  & $0.14$ & $5.76$  & $0.11$ & $5.26$  & $0.11$ & $4.76$  & $0.11$ \\
            \midrule
            \multirow{4}{*}{STL-10}      & 10                     & $0.25$                       & $1.39$                       & $0.18$                       & $1.24$                        & $\boldsymbol{0.02}$          & $\boldsymbol{0.01}$           & $0.54$                       & $0.70$                       & $0.26$                        & $1.39$                        & $0.25$                         & $1.39$                         & $0.25$                         & $1.38$                         & $0.05$              & $0.01$              & $1.79$               & $2.14$              & $2.12$              & $2.82$              & $0.27$  & $1.39$ & $0.06$  & $0.02$ & $0.15$  & $0.27$ & $0.36$  & $0.72$ \\
                                         & 20                     & $0.05$                       & $0.01$                       & $\boldsymbol{0.00}$          & $\boldsymbol{0.01}$           & $0.02$                       & $0.01$                        & $0.27$                       & $0.53$                       & $0.05$                        & $0.01$                        & $0.05$                         & $0.01$                         & $0.05$                         & $0.01$                         & $0.04$              & $0.01$              & $0.63$               & $0.63$              & $0.63$              & $1.58$              & $0.07$  & $0.01$ & $0.05$  & $0.02$ & $0.09$  & $0.02$ & $0.18$  & $0.12$ \\
                                         & 40                     & $0.05$                       & $0.01$                       & $\boldsymbol{0.00}$          & $\boldsymbol{0.01}$           & $0.01$                       & $0.01$                        & $0.16$                       & $0.45$                       & $0.05$                        & $0.01$                        & $0.05$                         & $0.01$                         & $0.05$                         & $0.01$                         & $0.04$              & $0.01$              & $0.38$               & $0.45$              & $0.13$              & $0.52$              & $0.07$  & $0.01$ & $0.05$  & $0.01$ & $0.08$  & $0.01$ & $0.17$  & $0.10$ \\
                                         & 250                    & $0.04$                       & $0.01$                       & $\boldsymbol{0.00}$          & $\boldsymbol{0.01}$           & $0.01$                       & $0.01$                        & $0.01$                       & $0.01$                       & $0.06$                        & $0.02$                        & $0.05$                         & $0.01$                         & $0.04$                         & $0.01$                         & $0.04$              & $0.01$              & $0.06$               & $0.08$              & $0.03$              & $0.02$              & $0.07$  & $0.02$ & $0.05$  & $0.01$ & $0.08$  & $0.02$ & $0.12$  & $0.03$ \\
                                         & 1000                   & $0.04$                       & $0.01$                       & $\boldsymbol{0.00}$          & $\boldsymbol{0.01}$           & $0.03$                       & $0.01$                        & $0.02$                       & $0.01$                       & $0.07$                        & $0.02$                        & $0.05$                         & $0.01$                         & $0.03$                         & $0.01$                         & $0.05$              & $0.01$              & $0.05$               & $0.02$              & $0.02$              & $0.01$              & $0.07$  & $0.02$ & $0.06$  & $0.02$ & $0.08$  & $0.02$ & $0.12$  & $0.03$ \\
            \midrule
            \multirow{6}{*}{ImageNet-1k} & 1000                   & $22.95$                      & $0.62$                       & $16.34$                      & $0.61$                        & $13.77$                      & $0.56$                        & $14.39$                      & $0.63$                       & $27.24$                       & $0.67$                        & $23.13$                        & $0.65$                         & $17.12$                        & $0.55$                         & $11.08$             & $0.51$              & $\boldsymbol{11.05}$ & $\boldsymbol{0.55}$ & $13.52$             & $0.53$              & $21.19$ & $0.70$ & $16.47$ & $0.62$ & $16.34$ & $0.62$ & $16.32$ & $0.60$ \\
                                         & 2000                   & $16.09$                      & $0.38$                       & $11.09$                      & $0.30$                        & $9.16$                       & $0.27$                        & $9.71$                       & $0.28$                       & $19.13$                       & $0.40$                        & $15.81$                        & $0.39$                         & $11.26$                        & $0.34$                         & $7.06$              & $0.24$              & $\boldsymbol{6.89}$  & $\boldsymbol{0.23}$ & $8.22$              & $0.25$              & $14.46$ & $0.38$ & $10.98$ & $0.29$ & $10.99$ & $0.23$ & $11.09$ & $0.27$ \\
                                         & 5000                   & $11.61$                      & $0.17$                       & $8.32$                       & $0.13$                        & $6.97$                       & $0.12$                        & $7.53$                       & $0.13$                       & $13.33$                       & $0.20$                        & $11.03$                        & $0.18$                         & $7.96$                         & $0.13$                         & $\boldsymbol{5.22}$ & $\boldsymbol{0.10}$ & $5.25$               & $0.09$              & $5.97$              & $0.12$              & $10.85$ & $0.14$ & $8.62$  & $0.11$ & $8.75$  & $0.11$ & $8.84$  & $0.12$ \\
                                         & 12811 (1 \%)           & $9.46$                       & $0.08$                       & $7.07$                       & $0.07$                        & $6.02$                       & $0.07$                        & $6.57$                       & $0.08$                       & $10.51$                       & $0.10$                        & $8.78$                         & $0.10$                         & $6.48$                         & $0.07$                         & $\boldsymbol{4.44}$ & $\boldsymbol{0.06}$ & $4.58$               & $0.07$              & $5.01$              & $0.08$              & $9.31$  & $0.09$ & $7.61$  & $0.07$ & $7.75$  & $0.09$ & $7.85$  & $0.09$ \\
                                         & 64058 (5 \%)           & $7.76$                       & $0.06$                       & $5.91$                       & $0.05$                        & $5.02$                       & $0.05$                        & $5.49$                       & $0.05$                       & $8.35$                        & $0.06$                        & $7.05$                         & $0.06$                         & $5.29$                         & $0.05$                         & $\boldsymbol{3.78}$ & $\boldsymbol{0.05}$ & $3.87$               & $0.05$              & $4.09$              & $0.04$              & $7.95$  & $0.06$ & $6.60$  & $0.05$ & $6.67$  & $0.05$ & $6.77$  & $0.06$ \\
                                         & 128116 (10 \%)         & $7.38$                       & $0.05$                       & $5.59$                       & $0.05$                        & $4.71$                       & $0.05$                        & $5.13$                       & $0.05$                       & $7.89$                        & $0.06$                        & $6.68$                         & $0.06$                         & $5.02$                         & $0.04$                         & $\boldsymbol{3.61}$ & $\boldsymbol{0.04}$ & $3.62$               & $0.04$              & $3.78$              & $0.04$              & $7.59$  & $0.06$ & $6.28$  & $0.05$ & $6.30$  & $0.05$ & $6.36$  & $0.05$ \\
            \bottomrule
        \end{tabular}
    }
\end{table*}

The results show that backbone size plays an important role for classification performance, with large backbones such as ViT-7B or ViT-H+ achieving the lowest Top-1 and Top-5 error rates for most datasets and settings.
An exception is the STL-10 dataset, where the two largest DINOv3 backbones (ViT-7B and ViT-H+) perform considerably worse than ViT-L, even though large ViTs generally tend to achieve better results.
Notably, \divaens{} maintains strong classification performance even with smaller backbones such as ViT-B (compare with \cref{tab:results_cifar10_cifar100_stl10,tab:results_imagenet}).
Furthermore, a comparison between ViT-based and CNN-based backbones shows that ViT-based architectures generally achieve lower Top-1 and Top-5 error rates.

\FloatBarrier

\bibliographystyle{unsrtnat}
\bibliography{bibliography}

\end{document}